\documentclass[10pt,twocolumn,letterpaper]{article}
\usepackage[pagenumbers]{cvpr}
\usepackage[T1]{fontenc}
\usepackage{amsmath,amssymb,booktabs}
\usepackage{colortbl}

\usepackage{float}

\definecolor{cvprblue}{rgb}{0.21,0.49,0.74}
\usepackage[pagebackref,breaklinks,colorlinks,allcolors=cvprblue]{hyperref}
\title{H-MoGe: Leveraging Human-Scale Cues for Metric Monocular Geometry}
\author{%
  Kaiwen Wang\textsuperscript{1,*}\quad
  Kaili Zheng\textsuperscript{1,*}\quad
  Wei Hu\textsuperscript{1}\quad
  Yiming Shi\textsuperscript{1}\quad
  Chenyi Guo\textsuperscript{1,\textdagger}\quad
  Ji Wu\textsuperscript{1,2,3,\textdagger}\\[4pt]
  {\small \textsuperscript{1}Department of Electronic Engineering, Tsinghua University
   \qquad \textsuperscript{2}College of AI, Tsinghua University}\\
  {\small \textsuperscript{3}Beijing National Research Center for Information Science and Technology}\\[2pt]
  {\small\ttfamily
    \{\href{mailto:wkw23@mails.tsinghua.edu.cn}{wkw23},\href{mailto:zkl25@mails.tsinghua.edu.cn}{zkl25},\href{mailto:huw26@mails.tsinghua.edu.cn}{huw26},\href{mailto:sym23@mails.tsinghua.edu.cn}{sym23}\}@mails.tsinghua.edu.cn}\\
  {\small\ttfamily
    \href{mailto:guochy@mail.tsinghua.edu.cn}{guochy@mail.tsinghua.edu.cn}\quad
    \href{mailto:wuji_ee@tsinghua.edu.cn}{wuji\_ee@tsinghua.edu.cn}}\\[2pt]
  {\small \textsuperscript{*}Equal contribution.\qquad
   \textsuperscript{\textdagger}Corresponding authors.}%
}
\newcommand{\paperAuthorNames}{Kaiwen Wang, Kaili Zheng, Wei Hu, Yiming Shi, Chenyi Guo, Ji Wu}
\hypersetup{pdfauthor={\paperAuthorNames}}

\usepackage{multirow,needspace}
\makeatletter
\let\cvprTitleBlock\@maketitle
\newcommand{\printSupplementTitle}{%
  \twocolumn[{\def\@title{\thetitle\\Supplementary Material}%
    \let\@author\paperAuthorNames\cvprTitleBlock}]}
\patchcmd{\@maketitle}{\vskip .375in}{\vskip .125in}{}{}
\patchcmd{\@maketitle}{\vspace*{24pt}}{\vspace*{14pt}}{}{}
\g@addto@macro\@maketitle{%
  \begin{center}
  \begin{minipage}{\textwidth}
  \centering
  \captionsetup{type=figure}
  \includegraphics[width=.825\linewidth]{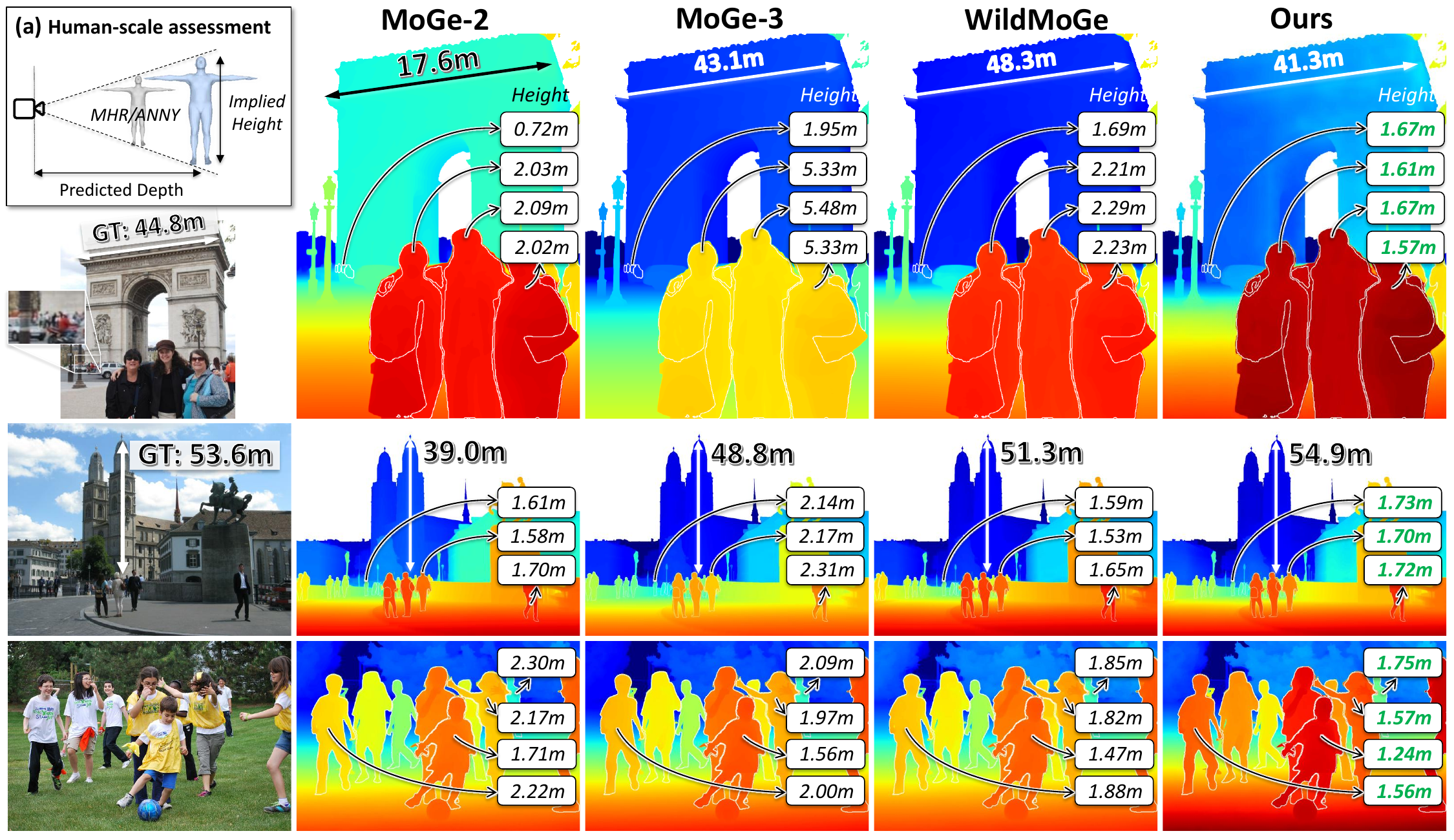}
  \caption{Existing monocular geometry models can produce inaccurate scene scale and implausible human heights. H-MoGe leverages human-scale cues to recover accurate scene geometry and more plausible human scales. Panel (a) infers human heights by uniformly scaling camera-coordinate meshes to predicted depth.}
  \label{fig:teaser}
  \end{minipage}
  \end{center}
}
\makeatother
\hypersetup{pdftitle={H-MoGe: Leveraging Human-Scale Cues for Metric Monocular Geometry}}
\begin{document}
\raggedbottom
\maketitle
\begin{abstract}
Recovering metric geometry from a single image remains challenging for monocular depth and point-map estimators. Human body size provides a physical reference for scene scale, yet this information remains underutilized, with human depths and scales often poorly estimated. We present H-MoGe, a model that leverages human-scale cues to refine metric monocular geometry. We obtain person-specific depth cues from off-the-shelf human mesh recovery models. A \textbf{H}uman-\textbf{S}cene \textbf{I}nteraction (HSI) module relates human-scale cues to the surrounding scene, followed by a Detail Refinement module that updates the initial depth. We combine human-scale supervision with a \textbf{H}uman-\textbf{C}ontext \textbf{A}ffine \textbf{C}oherence (HCAC) loss to maintain consistency between people and their surroundings during depth refinement. Experiments demonstrate improvements in both metric depth accuracy and human-scale plausibility. Across six evaluation sources, mean AbsRel decreases from 0.1863 to 0.1308 relative to MoGe-3, while the human-scale anomaly rate beyond $3\sigma$ on OASIS drops from 41.54\% to 2.27\%.

\end{abstract}

\section{Introduction}
Recovering metric 3D geometry from a single image requires estimating both scene structure and its physical scale. Recent monocular depth and point-map models recover increasingly detailed geometry across diverse images~\cite{unidepth2,metric3d2,depthpro,dav3,moge3}. Despite this progress, estimating the physical scale of a scene remains difficult, as many scenes lack explicit metric references. People, commonly found in everyday scenes, offer a relatively stable physical reference through their body size and can serve as metric anchors for monocular geometry.

However, scene reconstruction data do not always capture this source of metric information. Human motion violates the static-scene assumption of conventional multi-view reconstruction, so human regions often lack reliable depth labels. Real-world metric datasets also tend to concentrate on street scenes and indoor scans~\cite{metricscenes}, limiting the settings in which human geometry is observed. These gaps limit the supervision available for learning human-scale information across diverse scenes. Explicit human-scale cues can therefore help bridge these supervision gaps.

Recent advances in human modeling and reconstruction make these metric cues increasingly accessible. Parametric body models such as SMPL and MHR provide priors over human shape and size~\cite{smpl,mhr}, with ANNY extending this coverage across ages~\cite{anny}. Advances in human mesh recovery yield increasingly faithful body estimates aligned with the image~\cite{camerahmr,sam3dbody}. Given camera intrinsics, these estimates provide person-specific metric depth anchors. Beyond revealing metric errors (Fig.~\ref{fig:teaser}), these anchors can be leveraged to improve dense metric depth estimation by providing local references at different scene depths.

Human geometry has already been used to calibrate overall scene scale and, more recently, refine dense depth~\cite{hac,mfh,metrichmsr}. Conversely, scene geometry supports human placement~\cite{mahmr,annyfit}, and joint reconstruction methods recover people and scenes together~\cite{human3r,unish,show}, showing the value of connecting human and scene geometry. However, maintaining consistent metric scale across a scene remains challenging. WildMoGe observes that a model can reconstruct nearby people at reasonable sizes while substantially underestimating the size of distant structures~\cite{metricscenes}. In this case, a single global scale cannot correct the different errors across depth layers. This motivates learning spatially varying corrections from human depth anchors.

We present H-MoGe, a model that leverages human-scale cues to refine metric monocular geometry. Off-the-shelf human mesh recovery supplies person-specific depth cues under the given camera intrinsics. Each person is represented by a token combining its depth cues, image features and location. A \textbf{H}uman-\textbf{S}cene \textbf{I}nteraction (HSI) module integrates these tokens with scene features, and a Detail Refinement module predicts spatially varying corrections to the initial depth. To make the refined depth follow the human depth references, we apply human-scale supervision to each person. A complementary \textbf{H}uman-\textbf{C}ontext \textbf{A}ffine \textbf{C}oherence (HCAC) loss encourages the surrounding geometry to remain consistent with these corrections.

Experiments show improvements in metric scene depth and human-scale plausibility. Across six evaluation sources, H-MoGe reduces mean AbsRel from 0.1863 to 0.1308 relative to MoGe-3. On in-the-wild OASIS images, the human-scale anomaly rate beyond $3\sigma$ decreases from 41.54\% to 2.27\%. Using the refined geometry as a shared metric reference, simple alignment improves human placement on RH and MuPoTS. These results demonstrate benefits in both directions: human cues improve dense scene geometry, and the refined geometry improves metric human placement. Our contributions are:
\begin{itemize}[leftmargin=*,nosep]
\item Human-guided metric depth refinement that combines person-specific depth cues with scene features through HSI and Detail Refinement.
\item An HCAC loss that complements human-scale supervision by coupling each person with surrounding geometry during depth correction.
\item Evaluation across diverse imagery demonstrating improved metric depth and human-scale plausibility, together with downstream benefits for human placement.
\end{itemize}

\section{Related Work}
\paragraph{Monocular metric geometry.}
Recent monocular depth methods combine metric scale estimation with increasingly detailed scene structure~\cite{metric3d2,unidepth2,depthpro,dav3}. The MoGe family advances point-map estimation through relative geometry supervision, metric scale prediction and fine-detail refinement~\cite{moge,moge2,moge3}. WildMoGe addresses scale errors in unconstrained scenes through diverse metric reconstruction data and foreground-background depth completion~\cite{metricscenes}. We complement these approaches with explicit human-scale cues for dense geometry refinement.

\paragraph{Depth completion.}
Depth completion combines partial depth observations with image-based geometric priors to predict dense metric depth~\cite{omnidc,any2full,promptda,metricanything,priorda}. Human-derived cues provide a different input distribution: they densely cover individual bodies but leave much of the scene unobserved. The use of human-derived cues for depth completion remains relatively unexplored.

\paragraph{Human-scene reconstruction.}
Humans as Checkerboards calibrates monocular SLAM scale using recovered humans~\cite{hac}, while Metric from Human uses inpainted humans to recover metric scene scale~\cite{mfh}. These approaches primarily resolve overall scale rather than spatially varying depth errors. MetricHMSR goes further by using human depth anchors for per-pixel affine refinement~\cite{metrichmsr}, with scene-depth training and quantitative evaluation conducted on single-person indoor scenes~\cite{prox}. H-MoGe integrates person tokens with scene features, enabling person-specific interaction during depth refinement across diverse scenes.

The reverse direction uses scenes to improve human reconstruction. PROX introduces scene contact and non-penetration constraints~\cite{prox}, while DTO and ANNY-fit exploit scene-depth relationships to optimize human geometry and multiperson placement~\cite{mahmr,annyfit}. These methods leverage scene geometry to refine human reconstruction.

Joint reconstruction draws on both physical interaction and learned geometric priors. MOVER, JOSH and CRISP exploit human-scene contact and related constraints to recover scene layout, human motion or geometry suitable for simulation~\cite{mover,josh,crisp}. Human3R recovers multiple humans, scenes and cameras from video~\cite{human3r}; subsequent approaches incorporate body and depth priors, geometric correspondence, or coupled human-scene estimation~\cite{huprior3r,unish,show}. WildHSR uses human-derived scale supervision for in-the-wild reconstruction~\cite{wildhsr}.

H-MoGe links human mesh recovery and scene reconstruction by making dense metric depth refinement the primary objective. Human-scale cues provide local metric references, while scene predictions and features supply dense geometric context. Learning to combine them improves scene depth, which then serves as a shared metric reference for aligning independently recovered human meshes.

\begin{figure}[!ht]
\centering
\includegraphics[width=0.9\linewidth]{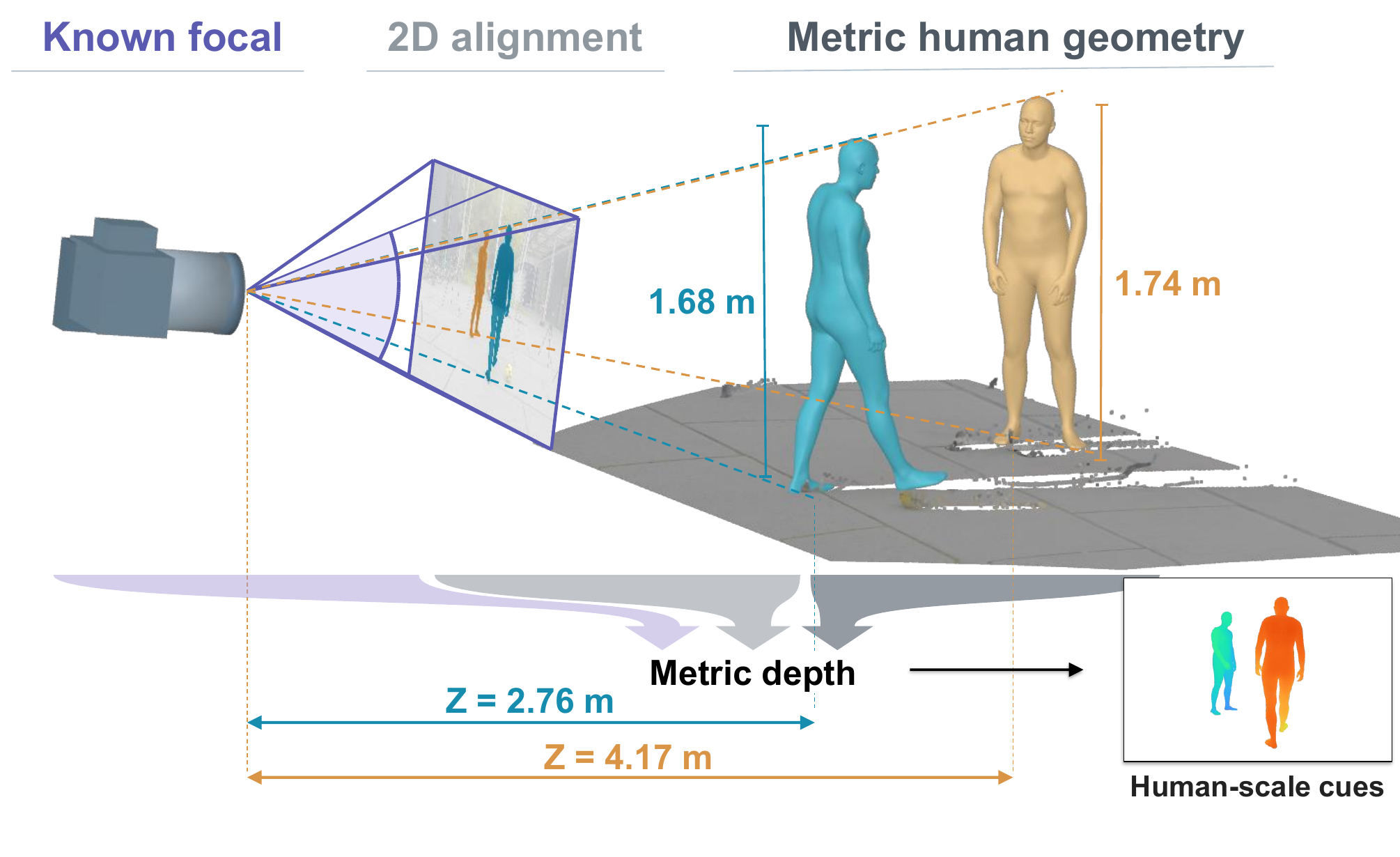}
\caption{\textbf{People as metric rulers.} Known focal length, metric body size and 2D alignment jointly determine human depth, providing metric cues at different scene locations.}
\label{fig:ruler}
\end{figure}
\section{Method}
\subsection{People as Metric Rulers}
Given an image $I$, camera intrinsics $K$ and an initial depth map $D_0$, our goal is to estimate refined metric depth $P$. Both depth maps represent distance along the camera's optical axis. Reconstructed human geometry supplies local depth references under the same camera intrinsics.

In Fig.~\ref{fig:ruler}, a segment of length $h$ parallel to the image plane spans $p$ pixels at depth $Z$. For focal length $f$ in pixels, perspective projection gives
\begin{equation}
 Z=\frac{fh}{p}.
 \label{eq:human-ruler}
\end{equation}
A body-size prior supplies the physical dimension needed to relate image extent to metric depth. For articulated people, we use the full mesh under perspective projection, accounting for pose and body orientation. A mesh with metric body size and 2D alignment provides a depth reference at the person's location. Conversely, uniformly scaling that mesh to predicted scene depth reveals the implied body size, as illustrated in Fig.~\ref{fig:teaser}(a).

\begin{figure*}[t]
\centering
\includegraphics[width=\linewidth]{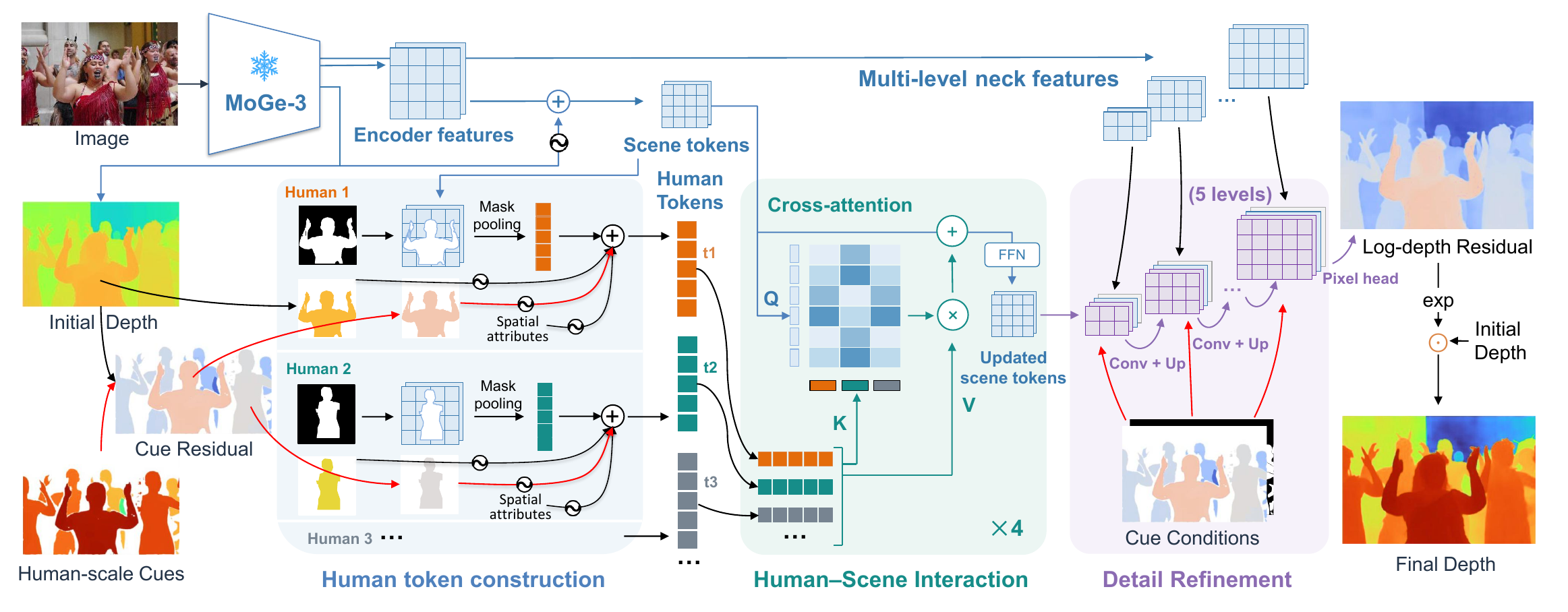}
\caption{\textbf{H-MoGe architecture.} Scene tokens fuse encoder features with depth-derived geometry. Human tokens combine pooled scene features, depth cues and spatial attributes. HSI updates scene tokens through cross-attention. Detail Refinement uses multi-level neck features and human cues to predict a log-depth residual, exponentiated and multiplied by the initial depth.}
\label{fig:architecture}
\end{figure*}
\subsection{Metric Human Depth Cues in the Wild}
We recover initial human meshes with SAM 3D Body~\cite{sam3dbody} and check their 2D alignment by comparing projected keypoints with ViTPose-H predictions~\cite{vitpose} to ensure reliable depth cues. Natural images also contain human appearances in visual media, reflections and human-shaped objects, whose reconstructed bodies do not provide metric references for the depicted scene. We retrieve potential non-physical humans with SAM 3~\cite{sam3} and use Qwen3.5~\cite{qwen35} to verify them, removing confirmed cases.

Body-size estimation also requires age-aware treatment of children. We utilize SAM 3 to retrieve child candidates and Qwen3.5 to verify them and predict age. The predicted age guides simplified ANNY fitting~\cite{anny,annyfit}, which adjusts age-related body shape and root position while retaining the recovered pose. For each retained person $i$, we rasterize the mesh under $K$ to obtain depth $H_i$ on its visible support $\Omega_i$. Further details on human depth cue construction are provided in the supplementary material.

\subsection{Human-Guided Residual Refinement}
\label{sec:refinement}
As shown in Fig.~\ref{fig:architecture}, H-MoGe refines the initial depth $D_0$ using the human depth cues constructed above. We encode each person as a token, use \textbf{H}uman-\textbf{S}cene \textbf{I}nteraction (HSI) to incorporate these cues into the scene representation, and apply Detail Refinement to predict a dense depth update. Frozen MoGe-3~\cite{moge3} supplies fused encoder features for scene tokens and multi-level neck features for refinement.

\paragraph{Token construction.}
Because the network predicts a correction to $D_0$, it needs the starting depth at each location. On the encoder grid, each scene token therefore combines image features $F$ with geometry $G$ encoding position, relative depth, overall scale and valid support. To form a token for person $i$, we average the scene tokens $S_0$ using the appearance mask $M_i$ as weights and add an embedding of the person's attributes $\mathbf a_i$.
\begin{align}
 S_0&=\operatorname{LN}\!\left(E_F(F)+E_G(G)\right),\\
 t_i&=\operatorname{LN}\!\left(\operatorname{Pool}_{M_i}(S_0)+E_a(\mathbf a_i)\right).
\end{align}
Here $E_F$, $E_G$ and $E_a$ are learned embeddings and $\operatorname{LN}$ denotes layer normalization. The median of $\log(H_i/D_0)$ over visible mesh pixels indicates how the person's depth cue compares with the initial estimate. The other attributes describe the person's relative depth, image position and extent, and whether a cue is available.

\paragraph{Human-Scene Interaction.}
HSI updates scene tokens by attending to the human tokens. For $N$ people, we form $U=[t_{\varnothing},t_1,\ldots,t_N]$, where $t_{\varnothing}$ is a learned null token that allows attention without selecting a particular person. At layer $\ell$, scene tokens $S_{\ell}$ act as queries and $U$ supplies keys and values:
\begin{equation}
 \widetilde S_{\ell}=S_{\ell}+\operatorname{MHA}\!\left(
 \operatorname{LN}(S_{\ell}),U,U\right).
\end{equation}
Here $\operatorname{MHA}$ denotes multi-head cross-attention. A feed-forward residual block with normalization produces $S_{\ell+1}$. Each scene location attends to all people, accessing person-specific cues beyond its neighborhood. Successive layers use the same human references. The updated tokens then enter Detail Refinement.

\paragraph{Detail Refinement.}
This module reshapes scene tokens into a spatial map and fuses it with frozen MoGe-3 neck features through a five-level decoder. Decoder conditions include $\log(H/D_0)$ (zero outside visible support), person-level ratios, masks and the geometric fields $G$. Successive decoding stages fuse the updated scene representation with finer image features to predict a log-depth residual $\Delta$. At pixel $u$, the refined depth is
\begin{equation}
 P(u)=D_0(u)\exp\!\big(\Delta(u)\big).
 \label{eq:residual}
\end{equation}
The exponential converts the residual into a positive depth multiplier. Unlike global scaling, this spatially varying update adjusts relative depths as well as overall scene scale. The neck features provide multi-scale image information for decoding the updated tokens into dense corrections with spatial detail from the image.

\begin{figure}[H]
\centering
\includegraphics[width=0.9\linewidth]{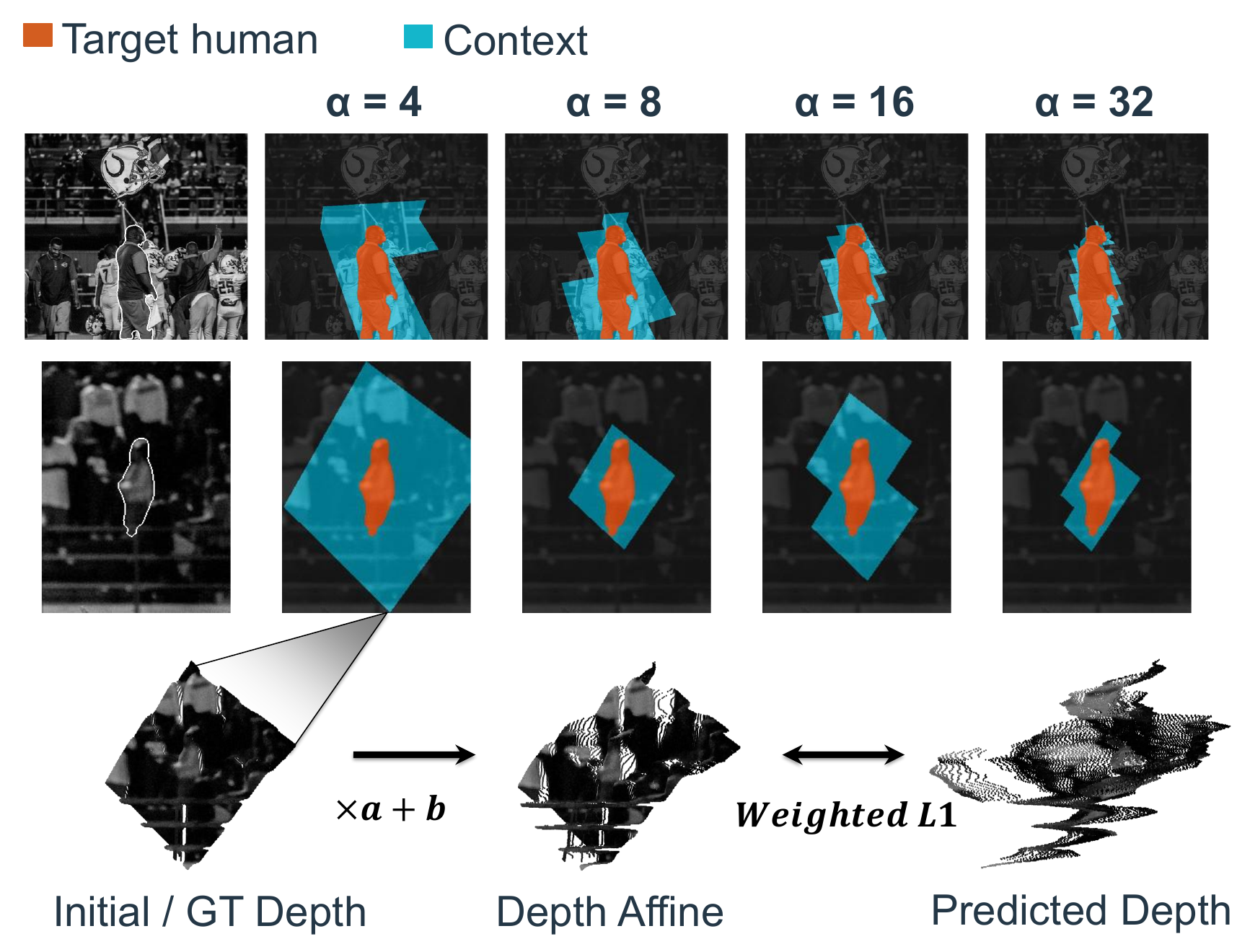}
\caption{\textbf{Human-Context Affine Coherence loss.} Each person (orange) is paired with context (cyan) at four partition resolutions. A shared depth-affine fit and a weighted $L_1$ loss encourage coherent refinement of the person and its surroundings.}
\label{fig:hcac}
\end{figure}
\subsection{Human-Scale and Context-Coherence Losses}
Human-scale supervision guides people toward their target metric depths. The HCAC loss couples these depth updates with the surrounding geometry.

\paragraph{Human scale loss.}
For each person $i$, we compare predicted and target depths averaged over the same visible support $\Omega_i$. The target $T$ is dense ground-truth depth where available and recovered human depth otherwise. Denoting the two means by $\mu_i(P)$ and $\mu_i(T)$, we define
\begin{equation}
 \ell_i^{\mathrm{human}}=\operatorname{SmoothL1}_{0.1}
 \left(\log\frac{\mu_i(P)}{\mu_i(T)}\right),
\end{equation}
with transition 0.1, averaged over people as $\mathcal L_{\mathrm{human}}$.

\paragraph{Human-Context Affine Coherence loss.}
The human scale loss supervises a person's mean depth but does not couple its correction to nearby surfaces. HCAC pairs the person's full valid support $\mathcal H_i$ with scene context $\mathcal S_{i,\alpha}$ (Fig.~\ref{fig:hcac}), where $\alpha$ denotes partition resolution. We select context using stochastic 3D partitions following MoGe-3~\cite{moge3}. Each region is $\mathcal R=\mathcal H_i\cup\mathcal S_{i,\alpha}$.

HCAC penalizes depth changes inconsistent with a shared affine transformation of the person and context. We fit reference depth $R$ to prediction $P$ within each region:
\begin{align}
 (a^*,b^*)&=\arg\min_{a,b}\sum_{u\in\mathcal R}\bar w_u
       \big(aR(u)+b-P(u)\big)^2,\label{eq:fit}\\
 &\text{subject to }a\geq1,\quad
       a\cdot\min_{u\in\mathcal R}R(u)+b\geq\epsilon.\nonumber
\end{align}
The fixed reference is dense ground truth where available, or $R=sD_0$ with a human-derived global scale $s$ otherwise. Weights $\bar w_u$ assign equal total mass to the person and context. The constraints prevent contraction of reference depth differences and keep transformed depths above $\epsilon=10^{-6}$. We differentiate through the constrained least-squares fit. We average balanced absolute residuals $|a^*R+b^*-P|$ over people and resolutions to obtain $\mathcal L_{\mathrm{HCAC}}$. The supplementary material details context construction and weighting.

\paragraph{Total loss.}
We group MoGe metric depth supervision~\cite{moge,moge2,moge3} and MoGe-3 full-scene geometric supervision~\cite{moge3} as $\mathcal L_{\mathrm{MoGe}}$. The total objective is
\begin{equation}
 \mathcal L=\mathcal L_{\mathrm{MoGe}}
 +\lambda_h\mathcal L_{\mathrm{human}}
 +\lambda_c\mathcal L_{\mathrm{HCAC}},
\end{equation}
with $\lambda_h=1$ and $\lambda_c=5$. The supplementary material specifies the base losses and source-specific supervision.

\section{Experiments}
\subsection{Experimental Setup}
\paragraph{Data.}
We train on ten sources spanning synthetic scenes, real-world captures and Internet imagery: BEDLAM~\cite{bedlam}, BEDLAM2.0~\cite{bedlam2}, EgoBody~\cite{egobody}, EgoHumans~\cite{egohumans}, SLOPER4D~\cite{sloper4d}, UrbanSyn~\cite{urbansyn}, Synscapes~\cite{synscapes}, the AerialMegaDepth~\cite{aerialmegadepth} and MegaScenes~\cite{megascenes} branches of MetricScenes~\cite{metricscenes}, and OASIS~\cite{oasis}. We evaluate on held-out scenes or sequences from six datasets, excluding known overlap with training data used by the base model or the methods included in our comparisons.

OASIS pseudo-supervision comes from its 110K training split. Evaluation uses 1,551 screened images from the separate 10K validation split. We use dataset-provided intrinsics for six-source evaluation and GT focal lengths from OASIS for its human depth cues. Camera-consistent zoom-in augmentation broadens focal-length coverage. 

\setcounter{table}{1}
\begin{table*}[!t]\centering
\caption{Metric depth estimation across six datasets. Dashes omit training-overlap evaluations and their means. AR denotes AbsRel; $\delta_1$ is reported in percent.}\label{tab:current-full}
\scriptsize\setlength{\tabcolsep}{3pt}
\resizebox{\textwidth}{!}{\begin{tabular}{lrrrrrrrrrrrrrr}\toprule
\multirow{2}{*}{Method} & \multicolumn{2}{c}{BEDLAM} & \multicolumn{2}{c}{BEDLAM2} & \multicolumn{2}{c}{EgoBody} & \multicolumn{2}{c}{EgoHumans} & \multicolumn{2}{c}{SLOPER} & \multicolumn{2}{c}{MegaScenes} & \multicolumn{2}{c}{Mean}\\
\cmidrule(lr){2-3}\cmidrule(lr){4-5}\cmidrule(lr){6-7}\cmidrule(lr){8-9}\cmidrule(lr){10-11}\cmidrule(lr){12-13}\cmidrule(lr){14-15}
 & AR$\downarrow$ & $\delta_1\uparrow$ & AR$\downarrow$ & $\delta_1\uparrow$ & AR$\downarrow$ & $\delta_1\uparrow$ & AR$\downarrow$ & $\delta_1\uparrow$ & AR$\downarrow$ & $\delta_1\uparrow$ & AR$\downarrow$ & $\delta_1\uparrow$ & AR$\downarrow$ & $\delta_1\uparrow$\\\midrule
\multicolumn{15}{l}{\textit{Monocular geometry}}\\
MapAnything~\cite{mapanything} & 0.3039 & 61.26 & 0.1894 & 68.98 & 0.1669 & 84.86 & 0.2166 & 68.93 & 0.2609 & 59.93 & 0.6446 & 0.52 & 0.2970 & 57.41\\
UniDepthV2~\cite{unidepth2} & 0.3902 & 31.09 & 0.2368 & 59.92 & 0.0695 & \underline{95.76} & 0.1663 & 77.98 & 0.1965 & 77.90 & 0.4227 & 22.75 & 0.2470 & 60.90\\
Metric3Dv2~\cite{metric3d2} & 0.3191 & 48.87 & 0.2496 & 49.55 & 0.0908 & 93.61 & 0.2075 & 64.16 & 0.2812 & 60.44 & 0.1990 & 61.38 & 0.2245 & 63.00\\
DAv3~\cite{dav3} & 0.3873 & 43.36 & 0.2068 & 63.28 & 0.0844 & 93.45 & 0.1867 & 73.79 & 0.2242 & 65.01 & 0.3221 & 23.28 & 0.2353 & 60.36\\
Depth Pro~\cite{depthpro} & - & - & 0.2662 & 39.59 & 0.1351 & 88.98 & 0.3191 & 41.18 & 0.5841 & 34.72 & 0.8028 & 0.06 & - & -\\
MoGe-2~\cite{moge2} & 0.3201 & 52.99 & 0.1768 & 71.58 & 0.0920 & 94.19 & 0.1799 & 77.98 & 0.1960 & 76.19 & 0.2487 & 39.38 & 0.2023 & 68.72\\
MetricAnything~\cite{metricanything} & 0.3276 & 58.59 & 0.1702 & 71.20 & 0.1299 & 83.58 & 0.2499 & 48.22 & 0.2176 & 72.67 & 0.2260 & 45.88 & 0.2202 & 63.36\\
WildMoGe~\cite{metricscenes} & 0.3057 & 47.79 & 0.2315 & 49.41 & 0.0849 & 94.15 & 0.1652 & 78.16 & 0.2115 & 73.33 & - & - & - & -\\
MoGe-3~\cite{moge3} & 0.3096 & 55.19 & 0.1523 & 77.14 & 0.0838 & 95.70 & 0.1822 & 77.70 & 0.2041 & 78.38 & 0.1860 & 72.65 & 0.1863 & 76.13\\
\midrule
\multicolumn{15}{l}{\textit{Global scaling}}\\
MapAnything+GS & \underline{0.2705} & 66.68 & 0.1528 & 78.29 & 0.0775 & 94.70 & 0.2128 & 68.62 & 0.1777 & 75.54 & 0.2025 & 59.25 & 0.1823 & 73.85\\
DAv3+GS & 0.2954 & 67.00 & 0.1511 & 77.88 & 0.0930 & 93.05 & 0.1982 & 72.04 & 0.1993 & 72.58 & 0.2033 & 58.59 & 0.1900 & 73.52\\
MoGe-2+GS & 0.2844 & 64.17 & 0.1570 & 75.18 & 0.0790 & 93.55 & 0.1847 & 75.27 & \underline{0.1559} & 81.39 & 0.1574 & 74.22 & 0.1697 & 77.30\\
MetricAnything+GS & 0.2824 & \underline{67.23} & \underline{0.1404} & \underline{79.19} & 0.0740 & 94.50 & 0.1894 & 73.27 & 0.1712 & 81.62 & \underline{0.1472} & \underline{74.38} & 0.1674 & 78.36\\
MoGe-3+GS & 0.2799 & 64.14 & 0.1510 & 76.28 & \underline{0.0671} & 95.74 & \underline{0.1615} & \underline{78.40} & \textbf{0.1503} & \underline{82.89} & 0.1634 & 72.93 & \underline{0.1622} & \underline{78.40}\\
\midrule
\multicolumn{15}{l}{\textit{Depth completion}}\\
PriorDA~\cite{priorda} & 0.5562 & 35.36 & 0.4411 & 34.68 & 0.3857 & 49.77 & 0.3678 & 29.12 & 0.6062 & 35.33 & 0.3686 & 33.25 & 0.4543 & 36.25\\
OMNI-DC~\cite{omnidc} & 0.4725 & 35.70 & 0.4127 & 37.57 & 0.2571 & 54.29 & 0.3835 & 24.75 & 0.2943 & 47.46 & 0.3204 & 42.51 & 0.3568 & 40.38\\
Any2Full~\cite{any2full} & 0.4141 & 42.71 & 0.3753 & 41.93 & 0.2768 & 60.11 & 0.3455 & 33.22 & 0.4570 & 40.37 & 0.3261 & 38.18 & 0.3658 & 42.75\\
\midrule
\textbf{H-MoGe} & \textbf{0.1870} & \textbf{74.32} & \textbf{0.0970} & \textbf{87.69} & \textbf{0.0583} & \textbf{96.10} & \textbf{0.1529} & \textbf{81.46} & 0.1594 & \textbf{85.59} & \textbf{0.1301} & \textbf{84.32} & \textbf{0.1308} & \textbf{84.91}\\\bottomrule\end{tabular}}
\end{table*}

\setcounter{table}{0}

\paragraph{Global scaling baseline.}
We evaluate \textbf{G}lobal \textbf{S}caling (GS) to measure the benefit of human cues through scale calibration alone~\cite{hac,mfh}. GS estimates one multiplier for the initial depth by aggregating per-person median log-depth ratios with visible-support weights, preserving relative depth structure. H-MoGe uses the original depth and human cues as network inputs.

\paragraph{Metrics.}
We report absolute relative error (AbsRel) and $\delta_1$ for metric depth, averaging over images within each source and then equally across sources. Depth is evaluated in meters without ground-truth scale alignment. On OASIS, we report the weighted Kendall disagreement rate (WKDR) for ordinal depth and human-scale anomaly rates beyond $3\sigma$ and $5\sigma$, defined in Sec.~\ref{sec:human-plausibility}. Bold and underlining mark the best and second-best scores, including ties.

\paragraph{Implementation.}
The model uses four HSI layers and HCAC partition resolutions $\alpha\in\{4,8,16,32\}$. We train for 15k updates on four NVIDIA RTX 4090 GPUs with a total batch size of 24. Each batch contains four OASIS images and 20 images sampled from the other nine sources. 

\subsection{Human-Scale Plausibility in the Wild}
\label{sec:human-plausibility}
\begin{table}[H]
\centering
\caption{Human-scale plausibility and ordinal depth accuracy on OASIS. Anomaly rates are shown without / with GS. All scores are percentages.}\label{tab:oasis}
\small
\setlength{\tabcolsep}{0pt}
\begin{tabular*}{\linewidth}{@{\extracolsep{\fill}}lccc@{}}\toprule
Method & WKDR$\downarrow$ & $>3\sigma\downarrow$ & $>5\sigma\downarrow$\\\midrule
ZoeDepth~\cite{zoedepth} & 25.32 & 81.61 / 21.11 & 70.91 / 13.33\\
DAv2 Metric~\cite{dav2} & 22.40 & 79.40 / 19.82 & 66.44 / 10.74\\
MapAnything~\cite{mapanything} & 22.51 & 35.03 / 10.35 & 20.91 / 4.62\\
UniDepthV2~\cite{unidepth2} & 21.21 & 50.84 / 11.07 & 35.91 / 5.44\\
Metric3Dv2~\cite{metric3d2} & 24.85 & 26.03 / 9.08 & 9.73 / 4.26\\
DAv3~\cite{dav3} & 21.79 & 27.43 / 10.85 & 10.25 / 4.20\\
Depth Pro~\cite{depthpro} & 21.79 & 31.60 / \underline{8.33} & 20.43 / \underline{3.53}\\
MoGe-2~\cite{moge2} & \underline{20.62} & 48.66 / 16.32 & 29.42 / 8.93\\
MetricAnything~\cite{metricanything} & 21.21 & 45.46 / 13.69 & 25.45 / 7.09\\
WildMoGe~\cite{metricscenes} & 21.18 & 44.52 / 15.40 & 24.96 / 8.10\\
MoGe-3~\cite{moge3} & \textbf{20.17} & 41.54 / 15.95 & 23.72 / 8.69\\
\midrule
\textbf{H-MoGe} & 22.39 & \textbf{2.27} & \textbf{0.90}\\
\bottomrule\end{tabular*}

\end{table}

\begin{figure}[!ht]
\centering
\includegraphics[width=\linewidth]{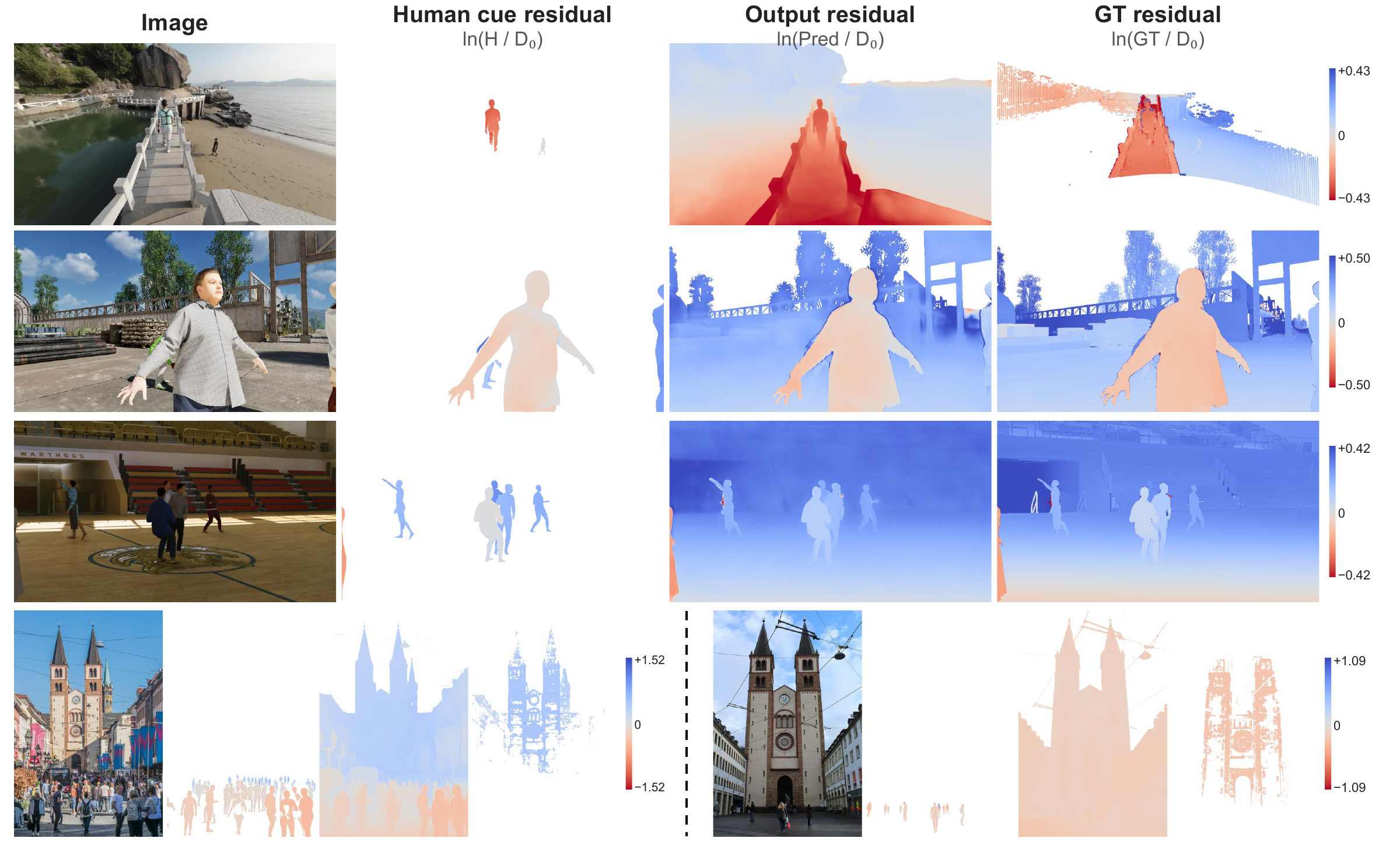}
\caption{Human-guided depth corrections extend to surrounding surfaces. Red and blue indicate decreased and increased depth relative to the initial prediction.}
\label{fig:residual-qualitative}
\end{figure}

\begin{figure*}[!t]
\centering
\includegraphics[width=\linewidth]{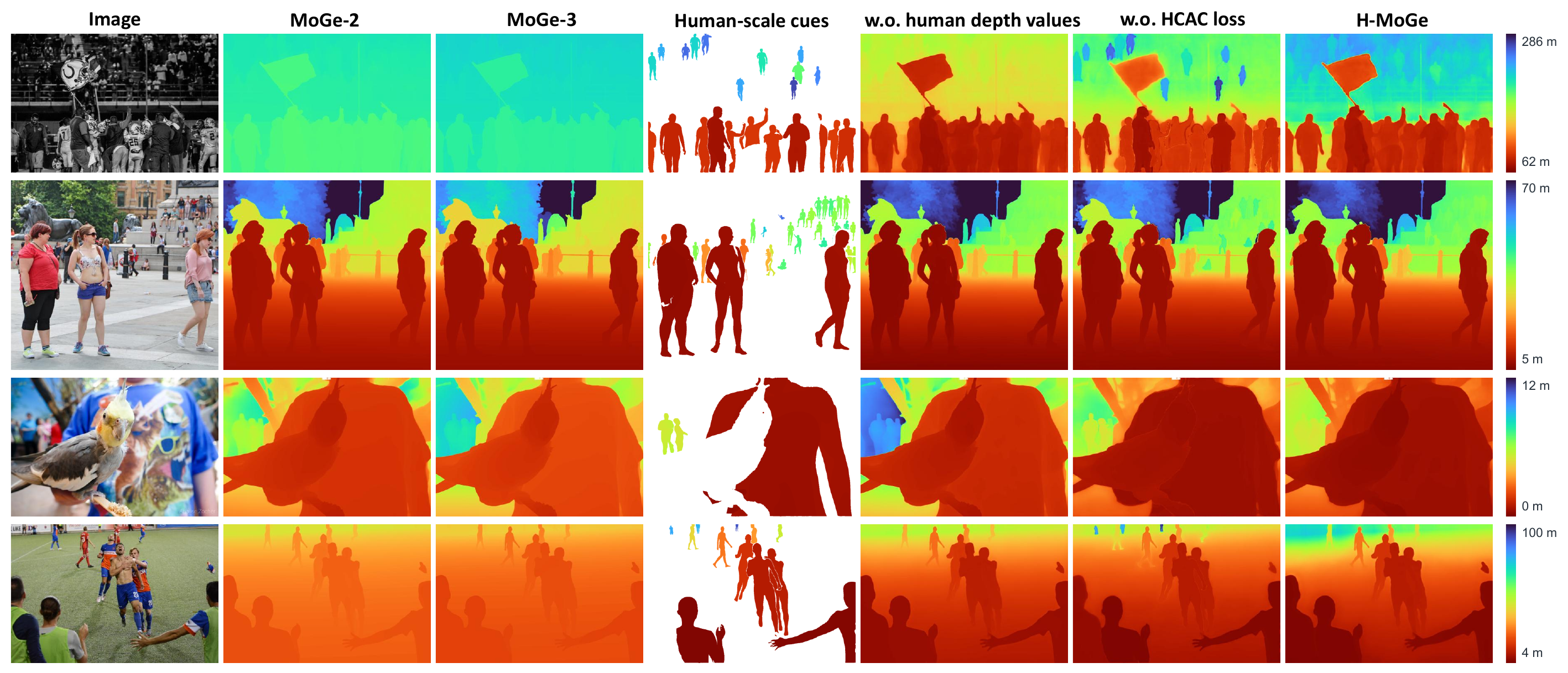}
\caption{Human-scale cues guide depth refinement across near and distant people. Compared with MoGe-2, MoGe-3 and the ablated variants, H-MoGe recovers clearer depth separation while maintaining coherent geometry around people.}
\label{fig:qual-layout}
\label{fig:hcac-qualitative}
\end{figure*}

\setcounter{table}{2}
We assess consistency with recovered human size by scaling meshes to predicted depth (Fig.~\ref{fig:teaser}(a)). Each person's median log-depth ratio is normalized by a relative height tolerance $\sigma_i$ derived from the body-size prior. We use a height tolerance of 0.1\,m for adults and adopt DTO's statistics for three child age groups~\cite{mahmr}, converting them to relative tolerances. The rates count people whose absolute normalized deviations exceed three or five. The supplementary material gives the child age groups and the exact formula for computing these normalized deviations.

Table~\ref{tab:oasis} evaluates human-scale plausibility and ordinal depth on OASIS. For each baseline, anomaly rates before and after GS appear to the left and right of the slash, respectively. MoGe-3 achieves the lowest WKDR among the compared methods, while 41.54\% of people exceed the $3\sigma$ scale threshold. Accurate depth ordering therefore does not necessarily imply plausible human scales. GS reduces the anomaly rate to 15.95\% without changing WKDR, since a global multiplier preserves depth ordering and ratios. H-MoGe further reduces the anomaly rate to 2.27\%, at the cost of increasing WKDR from 20.17\% to 22.39\%. Unlike GS, spatially varying corrections can change depth ordering, so closer agreement with human-scale references need not improve ordinal accuracy.

\subsection{Metric Scene Depth Estimation}
\paragraph{Comparison with monocular geometry models.}
Table~\ref{tab:current-full} compares monocular geometry models, five GS baselines and human-prompted depth completion across six sources. H-MoGe achieves the best six-source mean on both metrics, reducing AbsRel from 0.1863 to 0.1308 relative to MoGe-3 (29.8\%) and increasing $\delta_1$ from 76.13\% to 84.91\%. Both metrics improve on all six sources. Compared with MoGe-3+GS, mean AbsRel decreases by 19.4\%, with improvements in both metrics on five sources. Scene AbsRel falls from 0.1855 to 0.1307, versus 0.1637 with GS (Table~\ref{tab:ablation}), showing gains outside human regions.
\paragraph{Scene corrections from human cues.}
Figure~\ref{fig:residual-qualitative} compares human cue residuals $\log(H/D_0)$ with the predicted correction $\log(P/D_0)$. In the upper examples, corrections extend beyond human regions to the walkway, ground and background structures, broadly matching the ground-truth residual patterns. The lower examples show that people and background can receive corrections in different directions. The updates extend human cues to surrounding scene geometry.

\paragraph{Comparison with depth completion models.}
We evaluate PriorDA, OMNI-DC and Any2Full~\cite{priorda,omnidc,any2full} using the same visible human depth cues. Their mean AbsRel values are 0.4543, 0.3568 and 0.3658, respectively. Depth completion commonly uses sparse measurements distributed across foreground and background. Human cues instead densely cover individual bodies but leave much of the scene unobserved. For example, PriorDA obtains Human AbsRel of 0.0581 on BEDLAM but Scene AbsRel of 0.5934. This contrast shows that fitting human regions alone does not ensure accurate scene depth. Regional completion results are provided in the supplementary material.

\subsection{Ablations}
Table~\ref{tab:ablation} reports architecture and supervision ablations, with MoGe-3 and MoGe-3+GS as baselines.
\paragraph{Architecture.}
All variants use the same supervision. In \emph{w.o. human inputs}, we remove all person-specific inputs. We replace person tokens with image features pooled over a fixed $4\times4$ grid and retain the scene-depth conditions from $D_0$. Mean AbsRel rises from 0.1308 to 0.1462. In \emph{w.o. human depth values}, we remove only the numerical ratios between human depth and $D_0$. This gives 0.1421 mean AbsRel and a 19.84\% anomaly rate, versus 2.27\% for H-MoGe. Restoring the depth values lowers Scene AbsRel from 0.1412 to 0.1307, so their benefit extends beyond human regions. Removing HSI raises mean AbsRel to 0.1468 and WKDR to 24.71\%, showing that HSI improves both metric accuracy and depth ordering.
\begin{table}[H]\centering
\caption{Architecture and supervision ablations. Depth metrics average all six sources.}\label{tab:ablation}
\scriptsize
\setlength{\tabcolsep}{1pt}
\begin{tabular*}{\linewidth}{@{\extracolsep{\fill}}lrrrrr}\toprule
\multirow{2}{*}{Variant} & \multicolumn{3}{c}{Six-source mean} & \multicolumn{2}{c}{OASIS (\%)}\\
\cmidrule(lr){2-4}\cmidrule(l){5-6}
& Scene AR$\downarrow$ & AR$\downarrow$ & $\delta_1$(\%)$\uparrow$ & WKDR$\downarrow$ & $>3\sigma\downarrow$\\\midrule
\multicolumn{6}{l}{\textit{Baseline}}\\
MoGe-3 & 0.1855 & 0.1863 & 76.13 & \textbf{20.17} & 41.54\\
MoGe-3+GS & 0.1637 & 0.1622 & 78.40 & \textbf{20.17} & 15.95\\\midrule
\multicolumn{6}{l}{\textit{Architecture}}\\
w.o. HSI & 0.1467 & 0.1468 & 81.50 & 24.71 & \underline{1.58}\\
w.o. human inputs & 0.1449 & 0.1462 & 82.10 & 22.00 & 19.97\\
w.o. human depth values & 0.1412 & 0.1421 & 84.37 & 22.36 & 19.84\\\midrule
\multicolumn{6}{l}{\textit{Supervision}}\\
w.o. both losses & \underline{0.1283} & \underline{0.1289} & 84.99 & 23.36 & 12.21\\
w.o. human scale loss & 0.1349 & 0.1353 & \underline{85.04} & \underline{21.40} & 33.23\\
w.o. HCAC loss & \textbf{0.1277} & \textbf{0.1280} & \textbf{85.14} & 23.72 & \textbf{0.08}\\\midrule
\textbf{H-MoGe} & 0.1307 & 0.1308 & 84.91 & 22.39 & 2.27\\\bottomrule
\end{tabular*}

\end{table}

\paragraph{Supervision.}
We remove the human scale loss and HCAC loss individually and jointly. Without both losses, mean AbsRel is slightly lower (0.1289 versus 0.1308), but WKDR rises from 22.39\% to 23.36\% and human-scale anomalies increase from 2.27\% to 12.21\%. The full objective therefore balances metric depth accuracy with ordinal quality and human-scale plausibility. Removing the human scale loss alone increases the anomaly rate to 33.23\%, highlighting its role in anchoring human depth. Removing HCAC instead yields lower AbsRel and fewer scale anomalies, but raises WKDR from 22.39\% to 23.72\%. In the top row of Fig.~\ref{fig:hcac-qualitative}, the two rightmost panels show distant spectators as isolated depth patches without HCAC, whereas the full model keeps them coherent with the surrounding stands.

\paragraph{Qualitative comparison.}
Figure~\ref{fig:qual-layout} complements the ablations with comparisons against MoGe-2 and MoGe-3. In the stadium and sports-field examples, H-MoGe separates foreground people from distant spectators and the surrounding scene. Without human depth values, some distant people remain close to the foreground. The close foreground example also shows the person and the held bird being refined together.

\subsection{Downstream Human Placement}
Beyond scene depth estimation, we evaluate downstream placement of independently reconstructed people. On RH~\cite{bev}, we report the percentage of correct depth relations (PCDR) and depth-order accuracy (DOA) for non-tied pairs, using a 0.2\,m tolerance. On MuPoTS~\cite{mupots}, world-coordinate mean per-joint position error (W-MPJPE) and root mean absolute error (root-MAE) measure joint and camera-axis root-depth errors, both in millimeters.

Table~\ref{tab:placement} compares direct human mesh recovery, depth-guided optimization and alignment. Optimization and alignment use the same initial SAM3DB+ANNY meshes. Human3R uses single-image input. We use the same mesh scaling as in Fig.~\ref{fig:teaser}(a), now for placement. For person $i$, depth $D$ gives a factor on visible support $\Omega_i$:
\begin{equation}
 \gamma_i=\exp\!\left(\operatorname{median}_{u\in\Omega_i}\log\frac{D(u)}{H_i(u)}\right),\qquad \mathbf{X}'_i=\gamma_i\mathbf{X}_i.
\end{equation}
Here $\mathbf{X}_i$ is camera-coordinate human geometry. Scaling changes both height and depth while preserving articulation and image projection. Camera adaptation and optimization details are provided in the supplementary material.

\begin{table}[!ht]\centering
\caption{Human placement on RH and MuPoTS: direct recovery, depth-guided optimization and alignment to scene depth.}\label{tab:placement}
\scriptsize
\setlength{\tabcolsep}{2pt}
\resizebox{\linewidth}{!}{\begin{tabular}{lrrrrr}\toprule
\multirow{2}{*}{Method} & \multicolumn{3}{c}{RH (\%)} & \multicolumn{2}{c}{MuPoTS (mm)}\\
\cmidrule(lr){2-4}\cmidrule(l){5-6}
& PCDR$\uparrow$ & DOA$\uparrow$ & $>3\sigma\downarrow$ & W-MPJPE$\downarrow$ & root-MAE$\downarrow$\\\midrule
\multicolumn{6}{l}{\textit{Direct human mesh recovery}}\\
BEV~\cite{bev} & 68.27 & 95.63 & - & 279.11 & 237.58\\
MA-HMR~\cite{mahmr} & 72.90 & 97.52 & - & 273.44 & 186.01\\
Human3R~\cite{human3r} & - & - & - & 404.34 & 364.87\\
\midrule
Our init. (SAM3DB+ANNY) & 66.97 & 94.86 & - & \underline{171.33} & \underline{142.95}\\
\midrule
\multicolumn{6}{l}{\textit{Depth-guided optimization (MoGe-3)}}\\
ANNY-fit~\cite{annyfit} & 73.51 & 98.15 & 0.89 & 182.18 & 152.76\\
DTO~\cite{mahmr} & 71.93 & 97.23 & \textbf{0.00} & 175.75 & 146.41\\
DTO scale-only & 74.44 & 98.07 & 4.64 & 192.14 & 163.26\\
\midrule
\multicolumn{6}{l}{\textit{Alignment to scene geometry}}\\
Align(MoGe-2)~\cite{moge2} & 73.54 & 97.91 & 34.47 & 632.93 & 597.87\\
Align(MetricAnything)~\cite{metricanything} & 73.53 & 97.91 & 44.00 & 659.09 & 618.08\\
Align(MoGe-3)~\cite{moge3} & \underline{74.63} & \underline{98.20} & 34.14 & 640.25 & 606.91\\
Align(MoGe-3 + GS) & \textbf{74.68} & 98.02 & 3.49 & 179.09 & 148.08\\
\rowcolor{black!6}
\textbf{Align(H-MoGe)} & 74.58 & \textbf{98.25} & \underline{0.54} & \textbf{163.48} & \textbf{133.29}\\
\midrule
\multicolumn{6}{l}{\textit{Ablation (H-MoGe)}}\\
w.o. both losses & 74.16 & 97.99 & 5.00 & 217.22 & 187.82\\
w.o. human scale loss & 74.19 & 97.99 & 17.42 & 354.03 & 327.63\\
w.o. HCAC loss & 67.08 & 94.83 & \textbf{0.00} & 174.34 & 146.19\\
\bottomrule\end{tabular}}

\end{table}

\begin{figure}[!ht]
\centering
\includegraphics[width=\linewidth]{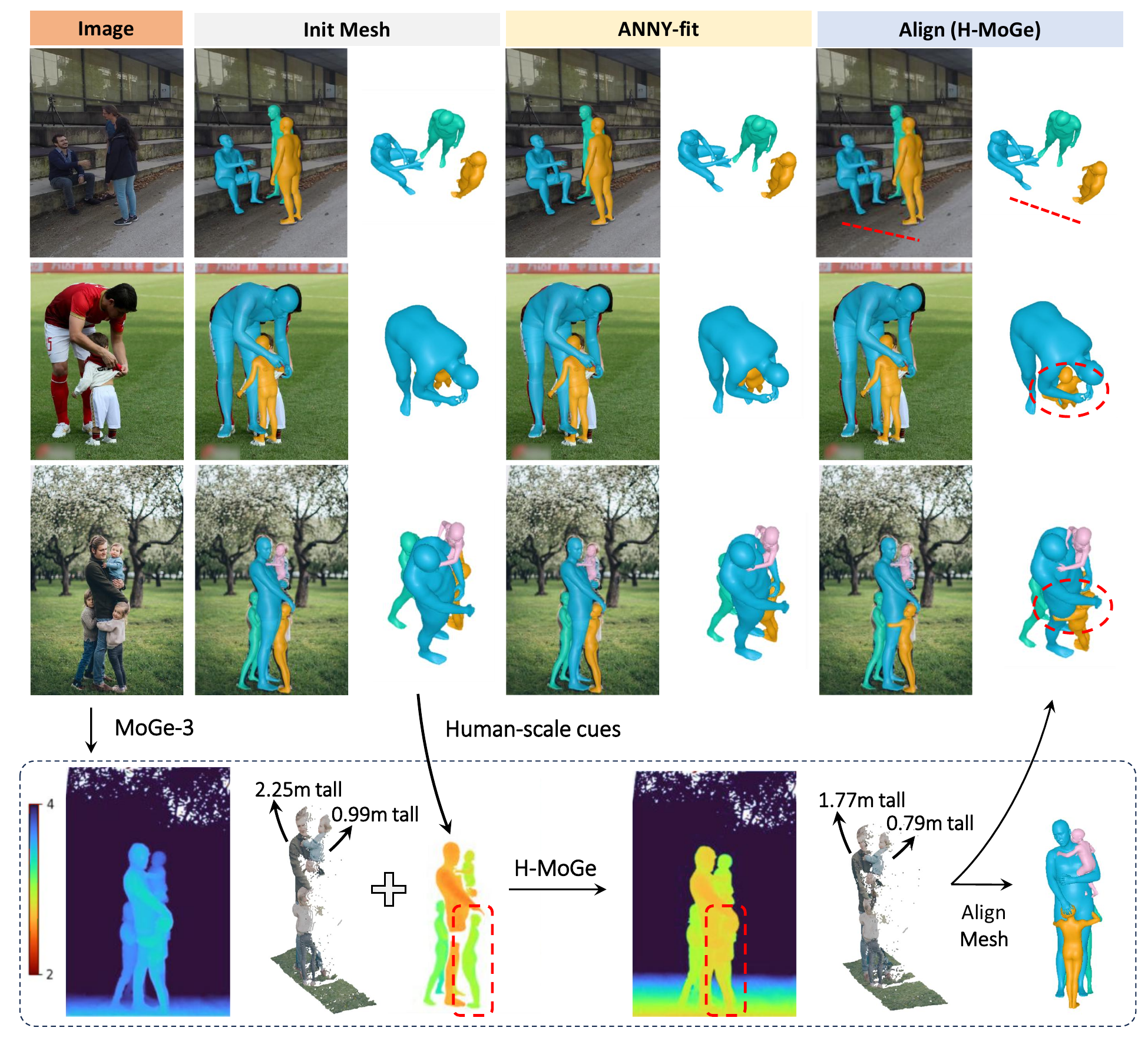}
\caption{Aligning people to H-MoGe improves their relative placement compared with the initial meshes and ANNY-fit. The bottom example shows depth refinement and the resulting human scales and alignment.}
\label{fig:placement-qualitative}
\end{figure}

On RH, aligning to H-MoGe gives comparable PCDR to MoGe-3+GS (74.58\% versus 74.68\%) and achieves the highest DOA of 98.25\%. It also reduces scale anomalies from 3.49\% to 0.54\%. On MuPoTS, W-MPJPE and root-MAE decrease from 171.33 and 142.95\,mm for the initial meshes to 163.48 and 133.29\,mm, the lowest among the compared methods. Root-MAE also improves over ANNY-fit (152.76\,mm) and DTO (146.41\,mm). Figure~\ref{fig:placement-qualitative} illustrates these improvements.

Supervision also affects placement. Removing both losses raises root-MAE to 187.82\,mm; removing human scale supervision alone gives 327.63\,mm. Without HCAC, RH PCDR falls to 67.08\% despite fewer scale anomalies, showing that plausible body size does not ensure correct relative placement. Together, these results support evaluating human scale and relative layout jointly when aligning independently reconstructed people to scene depth, since the two criteria capture different aspects of placement.

\section{Conclusion}
H-MoGe connects human priors and scene reconstruction through learned metric depth refinement. Human-scale cues guide dense scene corrections, while the HCAC loss encourages consistency with surrounding geometry. Experiments demonstrate improved metric depth and human-scale plausibility across diverse imagery. Simple alignment to the refined depth also improves human placement.

\section*{Acknowledgement}
This work was supported by the Beijing Natural Science Foundation (Grant No. L252171).

\section*{LLM Usage Statement}
The authors used LLMs and AI tools, including OpenAI Codex, to support manuscript preparation, literature organization, code implementation, experimental analysis, and figure preparation. The research ideas, hypotheses, scientific claims, and conclusions originate from the authors. The authors retain full responsibility for the implementation, experimental results, and all content of the paper.
{\small\emergencystretch=2em\bibliographystyle{ieeenat_fullname}\bibliography{references}}

\clearpage
\appendix
\setcounter{figure}{0}
\setcounter{table}{0}
\setcounter{equation}{0}
\renewcommand{\thefigure}{S\arabic{figure}}
\renewcommand{\thetable}{S\arabic{table}}
\renewcommand{\theequation}{S\arabic{equation}}
\renewcommand{\theHfigure}{supp.\arabic{figure}}
\renewcommand{\theHtable}{supp.\arabic{table}}
\renewcommand{\theHequation}{supp.\arabic{equation}}
\printSupplementTitle
\noindent Sections A--D describe the data, human cues, implementation and evaluation protocol. Sections E--F examine how human inputs, supervision, interaction and training data affect scene reconstruction, followed by comparisons with alternative refinement methods. Qualitative comparisons accompany the corresponding experiments. Section G provides downstream placement details, and Section H discusses limitations.
\section{Data and Experimental Protocol}
\label{sec:trainingdata}
For training and primary scene-depth evaluation, we use multi-person images with provided camera intrinsics and recoverable human cues. The RH placement experiment instead uses model-estimated focal lengths (Sec.~\ref{sec:native-placement}). Table~\ref{tab:trainingdata} summarizes the ten-source training mixture.

\begin{table*}[t]
\caption{The ten training sources and their provenance. AerialMegaDepth and MegaScenes denote the corresponding MetricScenes branches. }
\label{tab:trainingdata}
\centering\small
\begin{tabular}{lll}\toprule
Training source & Original publication & Source type / reporting distinction\\\midrule
BEDLAM & Black et al., CVPR 2023~\cite{bedlam} & Synthetic animated humans and scenes\\
BEDLAM2.0 & Tesch et al., NeurIPS 2025~\cite{bedlam2} & Synthetic humans and moving cameras\\
EgoBody & Zhang et al., ECCV 2022~\cite{egobody} & Captured interactions; source-specific valid supervision\\
EgoHumans & Khirodkar et al., ICCV 2023~\cite{egohumans} & Multiview human capture\\
SLOPER4D & Dai et al., CVPR 2023~\cite{sloper4d} & Urban human motion and scene capture\\
UrbanSyn & G\'omez et al., Neurocomputing 2025~\cite{urbansyn} & Synthetic scenes; training only\\
Synscapes & Wrenninge and Unger, 2018~\cite{synscapes} & Synthetic scenes; training only\\
AerialMegaDepth branch & Vuong et al.~\cite{aerialmegadepth}; MetricScenes~\cite{metricscenes} & MetricScenes reconstruction; training only\\
MegaScenes branch & Tung et al.~\cite{megascenes}; MetricScenes~\cite{metricscenes} & MetricScenes reconstruction; held-out groups for testing\\
OASIS & Chen et al., CVPR 2020~\cite{oasis} & In-the-wild images; no OASIS evaluation labels in training\\\bottomrule
\end{tabular}

\end{table*}
\subsection{Source Selection}
\label{sec:selection}
UrbanSyn and Synscapes are training-only sources because they are part of MoGe-2's training mixture~\cite{moge2}. We also exclude AerialMegaDepth from testing because of its shared MegaDepth provenance. AerialMegaDepth and MegaScenes are consumed through the metric reconstruction supplied by MetricScenes~\cite{metricscenes}. Its Stereo4D branch~\cite{stereo4d} is excluded from the main mixture following human-region scale-consistency checks. OASIS pseudo-supervision is constructed from its official 110K training split. The 1,551 evaluation images are screened from the separate official 10K validation split. Training uses recovered human geometry without OASIS depth or ordinal evaluation labels.

\subsection{Camera Augmentation and Human Pseudo-Supervision}
\label{sec:focalcoverage}
Focal length affects the conversion from projected body size to metric human depth. To broaden camera coverage, we use principal-point-centered zoom-in crops that retain at least two people. Intrinsics and spatial annotations are transformed consistently with cropping and resizing, preserving the scene's metric geometry. This differs from unconstrained random cropping, which may remove the multi-person evidence. OASIS supplies complementary natural-image supervision through recovered human geometry, without using its depth or ordinal evaluation labels. Section~\ref{sec:supp-data-augmentation} evaluates adding OASIS and then zoom-in to the training configuration.

\begin{figure}[H]
\centering
\includegraphics[width=\columnwidth]{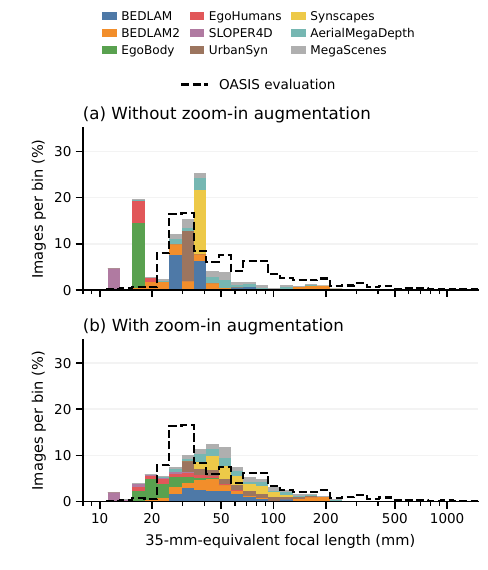}
\caption{Focal-length distributions without (top) and with (bottom) zoom-in augmentation. Colors denote training sources; the dashed line shows OASIS evaluation.}
\label{fig:supp-focal-distribution}
\end{figure}

Figure~\ref{fig:supp-focal-distribution} compares 2,000 paired non-OASIS training views before and after zoom-in with the 1,551 OASIS evaluation images. We report 35-mm-equivalent focal length, $36\,\mathrm{mm}\cdot f_x/W$, using the 36\,mm width of a full-frame sensor; $f_x$ and the unpadded image width $W$ are measured in pixels. Both training panels use the same samples and normalization. Zoom-in broadens coverage toward longer focal lengths; reconstruction gains are evaluated separately in Sec.~\ref{sec:supp-data-augmentation}.

\subsection{Evaluation Sets and Splits}
\label{sec:evaluation-details}
The six-source test set contains 5,307 images: 1,000 each from BEDLAM, BEDLAM2.0, EgoBody, EgoHumans and SLOPER4D, and 307 from MegaScenes. The separate OASIS evaluation contains 1,551 images and 7,787 people.

\paragraph{Split granularity.}
For SLOPER4D, we hold out the garden and running scenes and uniformly sample 500 images from each. For MegaScenes, we hold out ten scenes and evaluate all 307 images in them. For BEDLAM and BEDLAM2.0, 500 test images use new trajectories in training environments and 500 use held-out environments; all test trajectories are disjoint from training. EgoBody and EgoHumans are split by recording and sequence--camera pair, respectively.

\paragraph{Regional evaluation.}
Full-image and Scene averages cover all six sources. Human-region averages cover BEDLAM, BEDLAM2.0, EgoBody and SLOPER4D. We exclude EgoHumans and MegaScenes from Human evaluation because their human-region depth targets are unreliable, while retaining their Full and Scene evaluations. For each region, we average over images with valid ground truth within each source, then equally across sources.

\begin{figure}[t]
\centering
\includegraphics[width=\columnwidth]{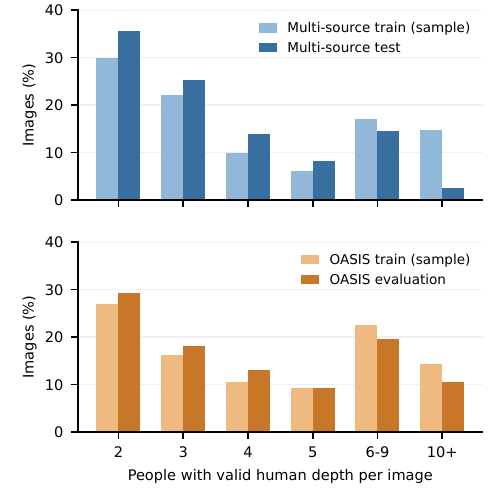}
\caption{People per image in training samples and evaluation sets, counting retained human depth cues.}
\label{fig:supp-people-distribution}
\end{figure}

\noindent Figure~\ref{fig:supp-people-distribution} summarizes the number of people with valid human depth after cue filtering. Training statistics use 790 distinct non-OASIS images and 160 OASIS images from an early training-log sample; evaluation statistics cover the full six-source test set and OASIS cohort. Percentages are normalized within each group.

\begin{figure*}[t]
\centering
\includegraphics[width=\textwidth]{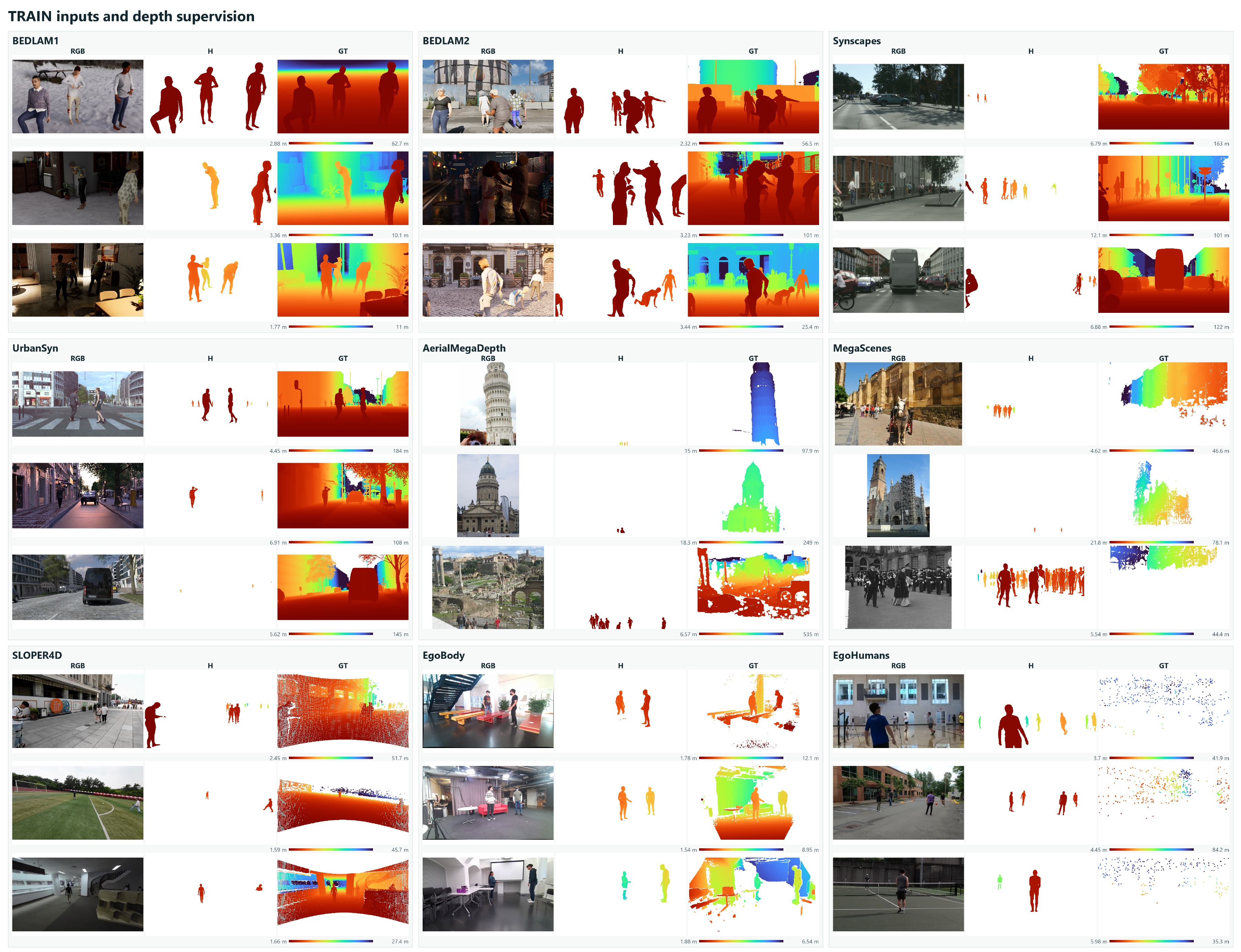}
\caption{Training images, recovered human cues $H$ and ground-truth depth from nine sources. White denotes unsupported depth; sparse observations are enlarged for visibility.}
\label{fig:supp-training-examples}
\end{figure*}

\subsection{Training Configuration}
AdamW uses a peak learning rate of $10^{-4}$ and weight decay 0.01, with a 200-update linear warm-up followed by cosine learning-rate decay. Gradients are clipped to a global norm of 1 after batch reduction. Invalid candidates are not replaced within a batch; losses are averaged over accepted images.

Non-OASIS sampling weights are 3 for BEDLAM, BEDLAM2.0, EgoBody and Synscapes; 2 for UrbanSyn, AerialMegaDepth and MegaScenes; and 1 for EgoHumans and SLOPER4D.

MoGe-3 uses 3,600 tokens and three refinement steps. Non-OASIS images use camera-consistent zoom-in with probability 0.95; OASIS uses full images. Evaluation uses native scoring coordinates.

\subsection{Training Examples}
Figure~\ref{fig:supp-training-examples} illustrates the variety of scenes and depth supervision in our training data, from dense synthetic depth to sparse real-world observations. Recovered human cues provide metric references within these scenes. OASIS supplies human pseudo-supervision and is omitted from this comparison of scene-depth targets.

\section{Human Depth Cue Construction}
\label{sec:mining}

\begin{figure*}[t]
\centering
\includegraphics[width=\textwidth]{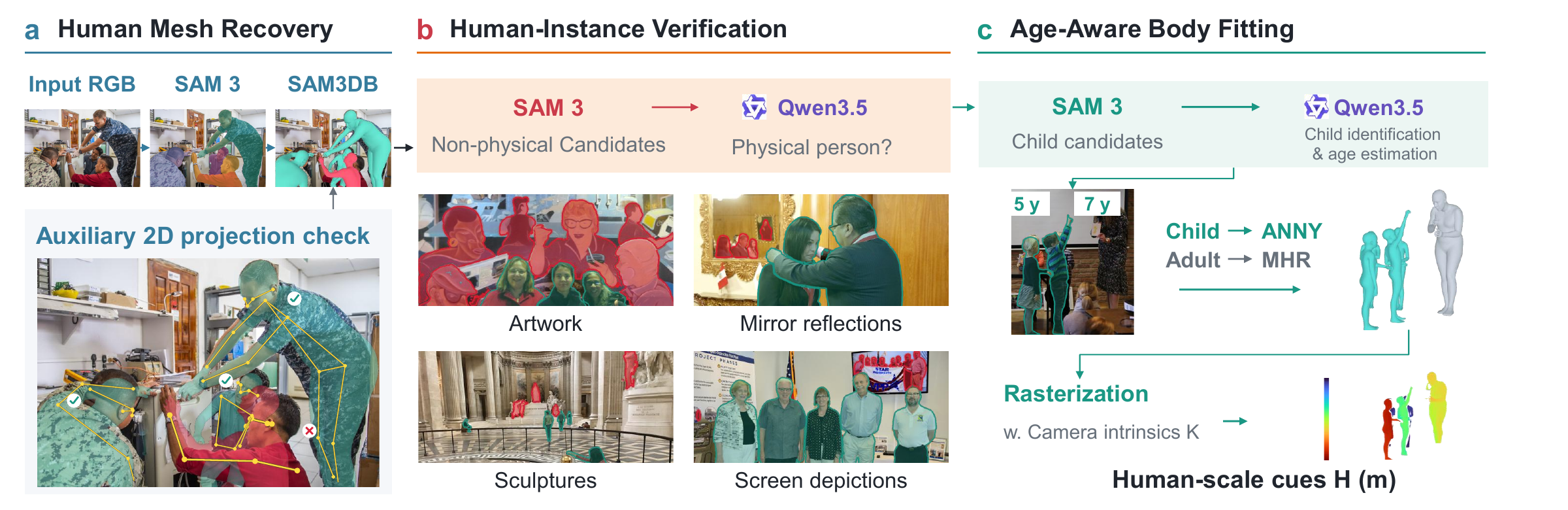}
\caption{Construction of human depth cues $H$: (a) human mesh recovery and projection checking, (b) non-physical instance screening, and (c) age-aware body fitting followed by rasterization with camera intrinsics $K$.}
\label{fig:supp-human-cue-pipeline}
\end{figure*}

Figure~\ref{fig:supp-human-cue-pipeline} summarizes the construction of $H$. We recover human meshes with SAM 3D Body~\cite{sam3dbody} and check their image alignment with ViTPose~\cite{vitpose}. SAM 3~\cite{sam3} and Qwen3.5-9B~\cite{qwen35} identify non-physical instances and child candidates. After removing non-physical instances and fitting age-conditioned ANNY bodies to children~\cite{anny,annyfit}, we rasterize the retained meshes with camera intrinsics $K$ to obtain visible metric human depth.

\paragraph{Projection consistency.}
We compare corresponding projected mesh landmarks and ViTPose detections using the 17 COCO keypoints, including the five facial landmarks. Points with detection confidence below 0.5 do not vote. The Euclidean image-space distance is normalized by the longer side of the person's bounding box. A correspondence is close when this distance is at most 0.15. A person passes when at least five landmarks are visible, at least four are close, and the close fraction is at least 0.70.

\subsection{Non-Physical Human Screening}
A detected person may be a depiction, a reflection or a human-like object (Fig.~\ref{fig:supp-human-cue-pipeline}(b)). We match person detections to candidate masks from the fourteen SAM~3 queries in Table~\ref{tab:supp-screening-queries}.

\begin{table}[ht]
\caption{SAM~3 queries for non-physical human candidates.}
\label{tab:supp-screening-queries}
\centering\small
\begin{tabular}{p{0.32\columnwidth}p{0.57\columnwidth}}\toprule
Category & Queries\\\midrule
Flat images & printed photograph; photo mural; painting; poster; person in a photograph\\
Screens & video wall; television screen\\
Human-like objects & human sculpture; toy figure; bas-relief human figure; human statue; mannequin\\
Reflections & mirror image of a person; mirror\\\bottomrule
\end{tabular}
\end{table}

On the OASIS training split, we consider SAM detections with confidence of at least 0.25. We remove a person detection directly if a SAM mask from one of the six flat-media categories has confidence above 0.5 and covers more than half of the person mask. We send other matches covering more than 10\% of the person mask to Qwen3.5. We remove instances it labels non-physical and retain those it labels physical or uncertain.

On the separate OASIS validation split, we send every SAM candidate that overlaps a person mask to Qwen3.5 for verification. We also screen for non-physical instances by hand when assembling the fixed evaluation cohort.

For each match sent to Qwen3.5, we show the marked full image, a padded crop and a view highlighting the target mask. In both screening tasks, the prompt follows the images in a single user message with no additional system instruction.

\begin{quote}\small\raggedright
Classify only the red-boxed target for a 3D human dataset. Image 1 is the full photo, Image 2 is a padded crop, and Image 3 is a localization aid: the exact target keeps its original RGB, surrounding context is dimmed, magenta is the target boundary, and red is the target box. The colors are geometric evidence, not a label. Return JSON keys label, medium, confidence, reason. label must be physical\_person, flat\_media\_person, reflection\_person, statue\_or\_object\_person, or uncertain. A person whose target mask belongs to a photograph, poster, billboard, mural, screen, monitor, projection, sign, or advertisement is flat\_media\_person. A living person merely standing beside or in front of media is physical\_person. Use reflection\_person for a reflected living person and statue\_or\_object\_person for mannequin/statue/doll/standee. Use uncertain if localization is genuinely ambiguous. reason under 14 words. /no\_think
\end{quote}

\paragraph{Non-physical human identification audit.}
We audit non-physical screening on 8,007 instances from the OASIS evaluation images: the 7,787 physical people in the fixed depth-evaluation cohort and 220 manually labeled non-physical instances. SAM retrieves 206 non-physical instances, and the complete pipeline correctly identifies 205, with 94.91\% precision and 93.18\% recall (Table~\ref{tab:supp-fake-routing}). This cohort-restricted audit excludes real people previously removed during cohort construction, so its precision does not measure the full upstream screening process.
\begin{table}[ht]
\caption{Non-physical human identification on the restricted OASIS audit subset. Precision and recall are percentages; the Qwen row is conditional on SAM selection and uses no direct rejection.}
\label{tab:supp-fake-routing}
\centering\small\setlength{\tabcolsep}{4pt}
\begin{tabular}{lrrr}\toprule
Stage & People & Precision & Recall\\\midrule
SAM candidates & 8,007 & 29.34 & 93.64\\
Qwen within SAM candidates & 702 & 94.91 & 99.51\\
Complete pipeline & 8,007 & 94.91 & 93.18\\\bottomrule
\end{tabular}
\end{table}

\subsection{Child Identification and Age-Aware Fitting}
After removing non-physical instances, we query SAM~3 with \texttt{child}. For each candidate, we first ask Qwen3.5 to estimate an age category and apparent age from the marked scene and two crops of the same person.

\begin{quote}\small\raggedright
Image 1 shows the full scene with the target person marked in red and tinted by the target mask cue. Image 2 is a tight crop of the same target person. Image 3 is the same crop with non-target pixels blacked out by the target mask cue. Use scene context only as supporting evidence, and classify only the marked target person. Return one compact JSON object only, with no markdown/code fence: \{"label":"adult","age\_years":30,"reason":"short"\}. The label must be one of: baby, kid, teen, adult. Use baby for roughly 0-3 years old, kid for roughly 4-11, teen for roughly 12-17, adult for 18+. age\_years must be your best integer estimate of apparent age; if ambiguous adult, use 30. If the person is too small, occluded, blurry, or ambiguous, choose adult age 30 unless there are clear child cues. Keep reason under 4 words. /no\_think
\end{quote}

We then ask whether the same person is 14 or younger. For this second prompt, the first image shows only the target person.

\begin{quote}\small\raggedright
Image 1 contains only the exact target person's pixels on black and defines the identity. Image 2 marks the same target in the full scene; Image 3 is its tight crop with non-target pixels dimmed. Decide whether only this target is age 14 or younger, and estimate its age. Use the target's face, body proportions, and scene scale; a nearby child is not evidence. SAM3 made a high-recall proposal but also proposes adults and older teens, so it is not proof. Your entire reply must be exactly one JSON object and nothing else, beginning with \{ and ending with \}: \{"label":"age\_15\_or\_older","age\_years":30\}. label must be either age\_14\_or\_younger or age\_15\_or\_older. /no\_think
\end{quote}

\paragraph{Age-conditioned fitting.}
If either prompt identifies the person as a child, we initialize ANNY with an estimated age in $[0,14]$. We use the age from the prompt that identified the child, or the mean of the two estimates rounded down if both did. If neither identifies a child, we keep the original body. To adjust body size without refitting the recovered pose, we optimize only root translation and age, keeping articulation and other shape parameters fixed. Adam runs for up to 20 steps with learning rates 0.015 and 0.02, respectively. The objective preserves the projected initialization with 512 surface anchors (weight 0.15), with translation and age priors weighted 0.02 and 0.08.

\paragraph{Child identification audit.}
We evaluate child identification on the same cohort used for depth evaluation, with 353 reference children and 7,434 nonchildren. Human reviewers verified the reference labels. SAM candidate selection attains high recall, while semantic verification substantially improves precision (Table~\ref{tab:child-routing}). The candidate-conditional Qwen result uses the 782 SAM candidates and excludes the child missed by candidate selection.
\begin{table}[ht]
\caption{Child identification on OASIS. Precision and recall are percentages; the Qwen row is conditional on SAM selection.}\label{tab:child-routing}
\centering\small
\setlength{\tabcolsep}{3pt}
\begin{tabular}{lrrr}\toprule
Stage & People & Precision & Recall\\\midrule
SAM candidates & 7,787 & 45.01 & 99.72\\
Qwen within SAM candidates & 782 & 98.52 & 94.60\\
Complete pipeline & 7,787 & 98.52 & 94.33\\
\bottomrule\end{tabular}

\end{table}

\section{Network and Supervision Details}
\subsection{Network Implementation}
\label{sec:network-implementation}
\paragraph{Conditioning depth corrections.}
We compute the initial scene depth $D_0$ with MoGe-3 at the same focal length we use to render the human depth cues. H-MoGe predicts a residual relative to $D_0$. We embed the initial geometry in the scene tokens and provide it alongside spatial human cues to the decoder.

\paragraph{Reusing frozen features.}
The frozen MoGe-3 encoder fuses intermediate DINOv2 patch features into a 1024-channel spatial map $F$. Its existing neck supplies five maps with channels $(1024,256,128,64,32)$ at nominal resolutions $(h,w)$ through $(16h,16w)$. We use $F$ for scene interaction and the neck maps for progressively finer decoding.

\paragraph{Scene tokens.}
Let $m$ mark valid image content with positive initial depth and let $c$ be its median log-depth. The geometric fields are $x,y$, $(\log D_0-c)m$, $m$ and $c\cdot m$. Centered log-depth represents relative scene structure, while $c$ retains the overall depth level removed by centering. Coordinates locate each observation and $m$ identifies valid support. Pointwise projections map $F$ and the resized fields to 512 channels; their sum is layer-normalized. The resulting scene tokens retain the encoder grid.

\paragraph{Person tokens.}
We pool scene tokens within each person's area-resized appearance mask and embed six attributes: median $\log(H_i/D_0)$ on visible support, median initial log-depth relative to $c$, mask-centroid coordinates, log area fraction and cue availability. The depth ratio specifies the person's suggested correction; the remaining attributes encode its scene depth, image location, extent and cue availability. A $6\!\rightarrow\!256\!\rightarrow\!512$ MLP embeds the attributes. Four eight-head cross-attention blocks update scene tokens using the same person tokens and a learned null token.

\paragraph{Dense conditions.}
The conditions in Table~\ref{tab:fine-conditions} preserve spatial cues lost during token pooling. Broadcasting $c$ retains the initial scene depth level. Pixelwise ratios retain local variation; person medians extend scale cues across appearance masks beyond visible mesh support. Separate masks distinguish missing evidence from agreement with $D_0$ (zero log-ratio).

The five decoding stages add projected neck features and conditions to the coarse interaction output or the upsampled preceding stage. The final head combines 32 learned channels with the conditions to predict $\Delta$, giving $P=D_0\exp(\Delta)$. To avoid diluting sparse human cues with zeros, their numerator and support are resized separately and divided on nonempty support (area downsampling, bilinear upsampling); other fields use bilinear interpolation.
\begin{table}[t]
\caption{Dense refinement conditions, grouped by role. Ratios express corrections relative to $D_0$.}
\label{tab:fine-conditions}
\centering\small
\begin{tabular}{cl}\toprule
Channel & Condition\\\midrule
1 & Pixelwise $\log(H/D_0)$ on visible support\\
2 & Visible human mesh-support mask\\
3 & Person appearance mask\\
4 & Relative initial log-depth $(\log D_0-c)m$\\
5 & Valid image-content mask $m$\\
6--7 & Normalized image coordinates $x,y$\\
8 & Image-median log-depth $c\cdot m$\\
9 & Person median $\log(H_i/D_0)$ on its mask\\
\bottomrule\end{tabular}
\end{table}

\subsection{Geometric Supervision}
\label{sec:lossdetails}
\paragraph{Supervision sources.}
All sources provide recovered human inputs. BEDLAM, BEDLAM2.0, UrbanSyn and Synscapes supply dense GT for geometric supervision. Other sources use metric observations where available and detached human-calibrated $D_0$ for coherence. OASIS has no metric or ordinal training labels. Sparse observations supervise only their measured locations, without filling unobserved regions.

\paragraph{Loss weights.}
We use $\mathcal L_{\mathrm{MoGe}}$ to denote the base geometric supervision adapted from the MoGe family~\cite{moge,moge2,moge3} for depth refinement. It combines metric-depth supervision, local-detail supervision and scene-wide geometric coherence:
$\mathcal L_{\mathrm{MoGe}}=\mathcal L_{\mathrm{metric}}+0.1\mathcal L_{\mathrm{grad}}+\mathcal L_{\mathrm{radial}}$.
Expanding the main paper's objective gives
\begin{align}
 \mathcal L={}&\mathcal L_{\mathrm{metric}}
 +0.1\mathcal L_{\mathrm{grad}}+\mathcal L_{\mathrm{radial}}\nonumber\\
 &+\mathcal L_{\mathrm{human}}
 +5\mathcal L_{\mathrm{HCAC}}.
\end{align}
Unavailable terms contribute zero.

\paragraph{Metric loss $\mathcal L_{\mathrm{metric}}$.}
This component of $\mathcal L_{\mathrm{MoGe}}$ uses measured depth to anchor the refinement in metric units. A robust penalty limits the influence of large residuals. Let $T_j$ be a valid metric GT observation at image coordinate $u_j$, and let $\mathcal S_{u_j}$ sample a raster at that coordinate. With the detached reference $W=sD_0$, we compare the sampled log correction with the GT-to-reference ratio:
\begin{align}
 e_j^{\mathrm{metric}}&=\mathcal S_{u_j}[\log(P/W)]
 -\log\frac{T_j}{\mathcal S_{u_j}[W]},\\
 \rho(e)&=\frac{\tau^2}{2\beta}\log\left(1+(e/\tau)^2\right),
 \quad \tau=0.2,\;\beta=0.1.
\end{align}
The metric term averages $\rho(e_j^{\mathrm{metric}})$ over valid observations and is zero when fewer than 32 remain. At raster-aligned observations, its residual reduces to $\log(P/T)$.

\paragraph{Gradient matching loss $\mathcal L_{\mathrm{grad}}$.}
We compute the horizontal and vertical Scharr derivatives of the log-depth error $e=\log P-\log T$ at six pyramid levels. We average their absolute values over valid dense-GT stencils and skip empty levels.

\paragraph{Radial-partition loss $\mathcal L_{\mathrm{radial}}$.}
Following the radial-partition local supervision in MoGe-3~\cite{moge3}, we constrain geometry across the scene by grouping points by viewing direction and logarithmic range. Random rotation varies cell boundaries at resolutions $\alpha\in\{4,8,16,32\}$. Our depth-based adaptation fits an affine reference $aR+b$ in every valid occupied cell, using dense GT where available and detached human-calibrated $D_0$ otherwise. We fit under the constraints $a\geq1$ and $aR+b\geq\epsilon$. Geometrically weighted residuals are normalized over valid pixels at each resolution, then averaged across resolutions. The weights and constrained solver are defined below and shared with HCAC. Unlike HCAC, this term covers all valid scene regions, including people, without balancing human and context contributions.

\paragraph{Human-scale loss $\mathcal L_{\mathrm{human}}$.}
For each person $i$, we use dense ground-truth depth as the target $T$ when available and the recovered human depth cue $H_i$ otherwise. Equation~(6) of the main paper compares the means of $P$ and $T$ over the same visible region $\Omega_i$.

\paragraph{HCAC loss $\mathcal L_{\mathrm{HCAC}}$.}
We construct neighborhoods at multiple scales to couple each person to both nearby surfaces and broader scene context. We reuse the radial partitions and resolutions of $\mathcal L_{\mathrm{radial}}$. Human-occupied cells select context; every region includes the full valid support of the target person. Context may include other people. Regions without scene support are omitted.

\paragraph{Regional weights.}
For a valid pixel $u$, let $X(u)$ be its reference 3D point in camera coordinates and $v(u)=X(u)/R(u)$ its camera ray. The geometric weight is
\begin{equation}
 g_u=\|X(u)\|_2^{-1},\quad
 w_u=\min(g_u,10\bar g)\,\frac{\|v(u)\|_1}{3},
\end{equation}
where $\bar g$ is the mean over valid reference points. The affine fit in $\mathcal R=\mathcal H_i\cup\mathcal S_{i,\alpha}$ uses the normalized weights
\begin{equation}
 \bar w_u=\begin{cases}
 w_u/(2\sum_{v\in\mathcal H_i}w_v),&u\in\mathcal H_i,\\
 w_u/(2\sum_{v\in\mathcal S_{i,\alpha}}w_v),&u\in\mathcal S_{i,\alpha}.
 \end{cases}
\end{equation}
Using these weights, the regional loss is
\begin{equation}
 \ell_{i,\alpha}=\left(\frac{1}{|\mathcal R|}\sum_{u\in\mathcal R}w_u\right)
 \sum_{u\in\mathcal R}\bar w_u
 \left|a^*R(u)+b^*-P(u)\right|.
\end{equation}
The normalized weights $\bar w_u$ give the person and its context half the total weight each. The mean of $w_u$ scales the loss for that region before we average over available scales within each person and then over eligible people to obtain $\mathcal L_{\mathrm{HCAC}}$. Fitting one affine transformation to both parts permits a shared depth adjustment while penalizing incompatible changes between them.

\paragraph{Affine fitting.}
The weighted least-squares problem in the main paper's Eq.~(\ref{eq:fit}) considers the unconstrained solution and the boundaries $a=1$ and $aR_{\min}+b=\epsilon$, where $R_{\min}=\min_{u\in\mathcal R}R(u)$. We select the feasible solution with minimum error. We use $\epsilon=10^{-6}$ and a unit-slope fallback for degenerate reference variance. Reference depths, region selection and geometric weights are detached; the selected affine parameters retain gradients with respect to the prediction.

\section{Evaluation and Baseline Details}
\paragraph{Metric depth and regions.}
For valid GT pixels $V$, we compute
\begin{align}
 \mathrm{AbsRel}&=\frac{1}{|V|}\sum_{u\in V}\frac{|D(u)-T(u)|}{T(u)},\\
 \delta_1&=\frac{1}{|V|}\sum_{u\in V}\mathbf{1}\!\left[\max\!\left(\frac{D(u)}{T(u)},\frac{T(u)}{D(u)}\right)<1.25\right].
\end{align}
Here $T$ is metric ground-truth depth and $D$ is the prediction restored to the native scoring coordinates. GT and its validity mask are not interpolated to fill missing observations. Full uses all valid GT pixels; Human and Scene intersect this support with the human region and its complement. A region with no valid GT contributes no image-level score, rather than a zero error. No GT-dependent scale or affine alignment is applied before metric evaluation.

Human evaluation covers four sources: BEDLAM, BEDLAM2.0, EgoBody and SLOPER4D. Human masks describe person extent and differ from visible mesh support used as input. All regional means first average eligible images within each source. OASIS-provided focal lengths determine cue construction and geometric evaluation cameras. For Depth Pro, matched saturation-excluded scores are available only for Full depth. We exclude BEDLAM because of training overlap and therefore report no six-source mean for Depth Pro. Raw and GS scores use the same mask excluding native predictions of at least 9999 m, without refitting the GS factor.

\paragraph{Real-source depth observations.}
EgoBody uses Kinect depth registered to the color camera through the calibrated depth-to-color transform, retaining the nearest optical depth at occupied pixels. SLOPER4D uses LiDAR points projected with the calibrated camera pose and intrinsics, likewise retaining the nearest depth. Their Human regions use projected body support. EgoHumans instead uses sparse, quality-filtered COLMAP tracks transformed to metric camera depth, with an exclusion band around official body rasters. Predicted person masks can extend beyond those rasters, so tracks within these masks are not verified human-surface GT. We therefore exclude EgoHumans from Human evaluation. No source fills unobserved depth for scoring.

\subsection{OASIS Metrics}
\label{sec:human-scale-assessment}
\paragraph{Ordinal depth.}
OASIS WKDR is evaluated on the original fixed pair annotations after restoring predictions to image coordinates. We retain annotated unequal-depth pairs ($<$ or $>$) and compare the binary decision $D(u_a)>D(u_b)$ with the annotated order, using a zero difference threshold. The reported rate is the total number of disagreeing pairs divided by the total number of valid pairs across images, rather than an unweighted average of image-level rates. Pairs with nonfinite or nonpositive predicted depth are counted as invalid and omitted from this denominator.

\begin{table*}[t]
\begin{minipage}{\textwidth}
\setlength{\abovecaptionskip}{4pt}\setlength{\belowcaptionskip}{2pt}
\renewcommand{\arraystretch}{.85}
\par\smallskip\begingroup
\captionof{table}{Depth accuracy in human regions, averaged over four sources. EgoHumans and MegaScenes are excluded because their human-region targets are unreliable. GS denotes global scaling; $\delta_1$ is in percent.}\label{tab:current-human}
\centering\scriptsize\setlength{\tabcolsep}{3pt}
\resizebox{0.77\textwidth}{!}{\begin{tabular}{lcrrrrrrrrrr}\toprule
\multicolumn{1}{c}{\multirow{2}{*}{Method}} & \multirow{2}{*}{GS} & \multicolumn{2}{c}{BEDLAM} & \multicolumn{2}{c}{BEDLAM2} & \multicolumn{2}{c}{EgoBody} & \multicolumn{2}{c}{SLOPER} & \multicolumn{2}{c}{Mean}\\
 & & AR$\downarrow$ & $\delta_1\uparrow$ & AR$\downarrow$ & $\delta_1\uparrow$ & AR$\downarrow$ & $\delta_1\uparrow$ & AR$\downarrow$ & $\delta_1\uparrow$ & AR$\downarrow$ & $\delta_1\uparrow$\\\midrule
UniDepthV2~\cite{unidepth2} &  & 0.3479 & 31.61 & 0.2634 & 60.11 & 0.0487 & 97.68 & 0.3304 & 76.67 & 0.2476 & 66.52\\
UniDepthV2 & $\checkmark$ & 0.0624 & 97.11 & 0.0884 & 95.96 & 0.0399 & 97.74 & 0.2433 & 86.95 & 0.1085 & 94.44\\
Metric3Dv2~\cite{metric3d2} &  & 0.1285 & 85.53 & 0.1781 & 68.19 & 0.0581 & 97.46 & 0.3124 & 70.68 & 0.1693 & 80.47\\
Metric3Dv2 & $\checkmark$ & 0.0750 & 96.19 & 0.0949 & 95.39 & 0.0448 & 97.63 & 0.1919 & 83.96 & 0.1016 & 93.29\\
DAv3~\cite{dav3} &  & 0.1980 & 64.64 & 0.1799 & 75.34 & 0.0827 & 96.55 & 0.2295 & 82.01 & 0.1725 & 79.63\\
DAv3 & $\checkmark$ & 0.1007 & 92.55 & 0.1265 & 92.35 & 0.0545 & 96.74 & 0.2156 & 82.95 & 0.1243 & 91.15\\
MoGe-2~\cite{moge2} &  & 0.1788 & 76.04 & 0.1320 & 87.26 & 0.0853 & 97.04 & 0.2516 & 70.05 & 0.1619 & 82.60\\
MoGe-2 & $\checkmark$ & 0.0631 & 97.35 & 0.0867 & 95.77 & 0.0429 & 97.46 & 0.1656 & 87.08 & 0.0896 & 94.42\\
MetricAnything~\cite{metricanything} &  & 0.1987 & 76.36 & 0.1205 & 87.73 & 0.1402 & 84.27 & 0.2677 & 70.46 & 0.1818 & 79.71\\
MetricAnything & $\checkmark$ & 0.0636 & 97.11 & 0.0830 & 96.29 & 0.0430 & 97.39 & 0.1882 & 86.89 & 0.0945 & 94.42\\
MoGe-3~\cite{moge3} &  & 0.1594 & 80.34 & 0.1104 & 91.99 & 0.0824 & 96.95 & 0.2612 & 73.85 & 0.1533 & 85.78\\
MoGe-3 & $\checkmark$ & 0.0616 & 98.03 & 0.0860 & 95.97 & 0.0415 & 97.53 & 0.1638 & 87.72 & 0.0882 & 94.81\\
\midrule
\textbf{H-MoGe} & - & 0.0433 & 99.12 & 0.0532 & 97.62 & 0.0428 & 97.49 & 0.1678 & 88.79 & 0.0767 & 95.76\\\bottomrule\end{tabular}}
\par\endgroup

\par\smallskip\begingroup
\captionof{table}{Depth accuracy in scene regions outside human masks. GS denotes global scaling; $\delta_1$ is in percent.}\label{tab:current-scene}
\centering\scriptsize\setlength{\tabcolsep}{3pt}
\resizebox{\textwidth}{!}{\begin{tabular}{lcrrrrrrrrrrrrrr}\toprule
\multicolumn{1}{c}{\multirow{2}{*}{Method}} & \multirow{2}{*}{GS} & \multicolumn{2}{c}{BEDLAM} & \multicolumn{2}{c}{BEDLAM2} & \multicolumn{2}{c}{EgoBody} & \multicolumn{2}{c}{EgoHumans} & \multicolumn{2}{c}{SLOPER} & \multicolumn{2}{c}{MegaScenes} & \multicolumn{2}{c}{Mean}\\
 & & AR$\downarrow$ & $\delta_1\uparrow$ & AR$\downarrow$ & $\delta_1\uparrow$ & AR$\downarrow$ & $\delta_1\uparrow$ & AR$\downarrow$ & $\delta_1\uparrow$ & AR$\downarrow$ & $\delta_1\uparrow$ & AR$\downarrow$ & $\delta_1\uparrow$ & AR$\downarrow$ & $\delta_1\uparrow$\\\midrule
UniDepthV2~\cite{unidepth2} &  & 0.3912 & 31.42 & 0.2299 & 60.61 & 0.0719 & 95.54 & 0.1496 & 81.07 & 0.1898 & 78.05 & 0.4227 & 22.75 & 0.2425 & 61.57\\
UniDepthV2 & $\checkmark$ & 0.2391 & 69.08 & 0.1646 & 72.07 & 0.0771 & 95.27 & 0.1512 & 80.72 & 0.1699 & 79.79 & 0.3311 & 35.14 & 0.1888 & 72.01\\
Metric3Dv2~\cite{metric3d2} &  & 0.3327 & 46.22 & 0.2561 & 47.89 & 0.0946 & 93.18 & 0.1923 & 66.62 & 0.2790 & 59.86 & 0.1989 & 61.38 & 0.2256 & 62.53\\
Metric3Dv2 & $\checkmark$ & 0.2822 & 63.71 & 0.1727 & 72.41 & 0.0869 & 93.92 & 0.1767 & 75.47 & 0.2066 & 74.78 & 0.1791 & 73.36 & 0.1840 & 75.61\\
DAv3~\cite{dav3} &  & 0.4000 & 41.88 & 0.2099 & 61.95 & 0.0861 & 92.85 & 0.1699 & 76.78 & 0.2247 & 63.98 & 0.3221 & 23.28 & 0.2354 & 60.12\\
DAv3 & $\checkmark$ & 0.3088 & 65.20 & 0.1522 & 76.30 & 0.0975 & 92.48 & 0.1835 & 74.84 & 0.1992 & 71.92 & 0.2032 & 58.59 & 0.1908 & 73.22\\
MoGe-2~\cite{moge2} &  & 0.3299 & 51.35 & 0.1787 & 70.20 & 0.0932 & 93.80 & 0.1629 & 81.12 & 0.1927 & 76.65 & 0.2487 & 39.38 & 0.2010 & 68.75\\
MoGe-2 & $\checkmark$ & 0.3006 & 61.72 & 0.1634 & 72.63 & 0.0834 & 93.05 & 0.1696 & 78.12 & 0.1558 & 80.99 & 0.1574 & 74.22 & 0.1717 & 76.79\\
MetricAnything~\cite{metricanything} &  & 0.3362 & 57.34 & 0.1743 & 69.42 & 0.1290 & 83.45 & 0.2338 & 50.12 & 0.2148 & 72.92 & 0.2260 & 45.89 & 0.2190 & 63.19\\
MetricAnything & $\checkmark$ & 0.2979 & 65.05 & 0.1452 & 77.19 & 0.0776 & 94.13 & 0.1747 & 75.92 & 0.1708 & 81.24 & 0.1471 & 74.38 & 0.1689 & 77.98\\
MoGe-3~\cite{moge3} &  & 0.3213 & 53.34 & 0.1551 & 75.65 & 0.0845 & 95.52 & 0.1648 & 80.85 & 0.2012 & 78.72 & 0.1859 & 72.66 & 0.1855 & 76.12\\
MoGe-3 & $\checkmark$ & 0.2965 & 61.62 & 0.1571 & 73.82 & 0.0700 & 95.50 & 0.1454 & 81.39 & 0.1500 & 82.55 & 0.1634 & 72.93 & 0.1637 & 77.97\\
\midrule
\textbf{H-MoGe} & - & 0.1971 & 72.59 & 0.1008 & 86.68 & 0.0601 & 95.91 & 0.1367 & 84.43 & 0.1594 & 85.37 & 0.1301 & 84.33 & 0.1307 & 84.88\\\bottomrule\end{tabular}}
\par\endgroup
\end{minipage}
\end{table*}

\paragraph{Reference-relative body scale.}
We measure whether placing a recovered person at the predicted scene depth requires a large change in body size. Let $H_i$ be the reference mesh depth on visible support $\Omega_i$, $h_i$ its body height, and $D$ the evaluated prediction. We compute
\begin{equation}
 r_i=\operatorname{median}_{u\in\Omega_i}\log\frac{D(u)}{H_i(u)},\qquad
 q_i=\frac{|r_i|}{\sigma_i},\qquad \sigma_i=\frac{s_i}{\mu_i}.
\end{equation}
Scaling the camera-coordinate mesh by $\exp(r_i)$ aligns it to the predicted depth and implies a height $\widehat h_i=h_i\exp(r_i)$, as illustrated in Fig.~\ref{fig:teaser}(a). Thus $r_i=\log(\widehat h_i/h_i)$ measures the relative scale discrepancy. The reported $>k\sigma$ rate is the proportion of people with $q_i>k$, for $k\in\{3,5\}$.

For adults, $\mu_i=h_i$ and $s_i=0.10$\,m. Following DTO~\cite{mahmr}, children in the estimated age bands $[0,3)$, $[3,8)$ and $[8,15)$ years use height-mean and standard-deviation pairs $(\mu_i,s_i)$ of $(0.801,0.126)$, $(1.122,0.120)$ and $(1.477,0.156)$ meters, respectively. These priors set the relative tolerance $\sigma_i$; the reference depth $H_i$ and the residual centre remain person-specific. Here $\sigma_i$ specifies body-size tolerance rather than depth-prediction uncertainty.

For adults, the $3\sigma$ threshold corresponds to an implied height outside $[h_i e^{-0.30/h_i},h_i e^{0.30/h_i}]$, approximately a 30\,cm change around the recovered height. The anomaly rate measures scale consistency with the recovered meshes.

\subsection{Global Scaling Baseline}
\label{sec:hs-baseline}
\label{sec:calibration}
For the GS baseline, write $r=\log H-\log D_0$ on valid, positive overlapping support. The support-weighted estimate is
\begin{equation}
 b=\frac{\sum_i n_i\operatorname{median}_{u\in\Omega_i}r(u)}{\sum_i n_i},\qquad
 D_c=\exp(b)D_0.
 \label{eq:calibration}
\end{equation}
Here $n_i=|\Omega_i|$. We fit on native pixels using the same predicted human geometry across depth models. Human-scale calibration also supplies geometric loss references when dense ground truth is unavailable; it does not replace the network input $D_0$.

\section{Additional Results and Ablations}
We first examine where H-MoGe improves on global scaling. We then vary the human inputs, loss terms, interaction depth and training setup to measure their effects on depth accuracy and ordering.

\subsection{Regional and Per-Source Results}
\label{sec:sourcetables}
Tables~\ref{tab:current-human} and~\ref{tab:current-scene} complement the full-image results in Table~\ref{tab:current-full} of the main paper by reporting per-source accuracy inside and outside human masks, respectively.

Relative to MoGe-3+GS, H-MoGe lowers four-source mean Human AbsRel from 0.0882 to 0.0767. The gains come from the synthetic BEDLAM and BEDLAM2.0 datasets. On EgoBody and SLOPER4D, which have measured human depth, AbsRel rises by 0.0013 and 0.0040, respectively. Mean Scene AbsRel falls from 0.1637 to 0.1307, with lower error on five of six sources.

\par\Needspace{23\baselineskip}
\paragraph{Age-group breakdown.}
Table~\ref{tab:supp-age-groups} groups the OASIS scale results using human-reviewed child labels: 353 people receive child evaluation priors and 7,434 receive the adult prior. These labels determine evaluation tolerances only; the automatically constructed meshes and input depth cues remain unchanged. H-MoGe reduces reference-relative anomalies in both groups compared with MoGe-3 and GS. The thresholds use different body-size tolerances across age groups; their absolute rates therefore should not be interpreted as a comparison of metric-depth accuracy between children and adults. This is an evaluation breakdown, not an ablation of age-aware mesh fitting.
\begin{table}[H]
\caption{OASIS human-scale anomaly rates (\%) by the evaluation age prior. Child and adult groups contain 353 and 7,434 people, respectively.}
\label{tab:supp-age-groups}
\centering\small\setlength{\tabcolsep}{4pt}
\begin{tabular}{lrrrr}\toprule
& \multicolumn{2}{c}{Child prior} & \multicolumn{2}{c}{Adult prior}\\
\cmidrule(lr){2-3}\cmidrule(lr){4-5}
Method & $>3\sigma$ & $>5\sigma$ & $>3\sigma$ & $>5\sigma$\\\midrule
MoGe-3 & 33.14 & 17.56 & 41.94 & 24.01\\
MoGe-3+GS & 14.45 & 6.23 & 16.02 & 8.81\\
H-MoGe & 0.28 & 0.00 & 2.37 & 0.94\\
\bottomrule\end{tabular}
\end{table}

\begin{figure*}[!tp]
\centering
\includegraphics[width=.975\textwidth]{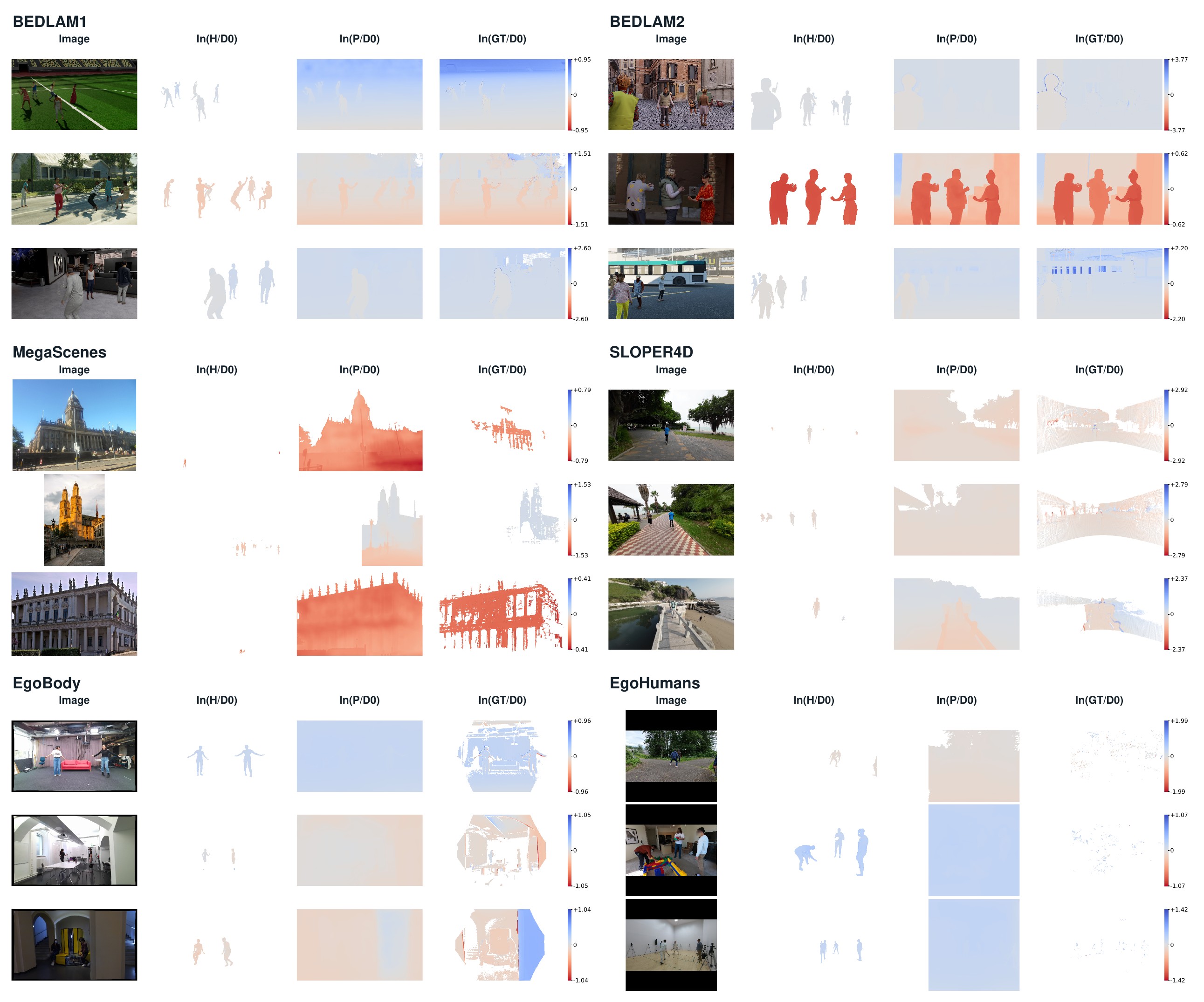}
\caption{Additional qualitative results across six sources. Human cues and predicted and ground-truth corrections are expressed as log-depth ratios to $D_0$, with a shared symmetric color scale. Red and blue indicate decreased and increased depth; white denotes invalid support.}
\label{fig:supp-test-depth}
\end{figure*}

\paragraph{Additional qualitative results.}
Figure~\ref{fig:supp-test-depth} compares human cues and predicted and ground-truth corrections across six sources. Ratios to the initial depth $D_0$ show how refinement extends from people to surrounding surfaces. Sparse ground truth is shown only at observed locations, with enlarged markers for visibility.

\subsection{Regional Effects of Human Cues}\label{sec:supp-human-inputs}
\paragraph{Input ablation settings.}
In \emph{w.o. human depth values}, we zero the pixelwise $\log(H/D_0)$ in decoder channel~1 and the per-person median $\log(H_i/D_0)$ in both decoder channel~9 (Table~\ref{tab:fine-conditions}) and the first person-token attribute. All other decoder channels and person-token attributes are retained. The \emph{w.o. human inputs} variant removes all person-specific inputs and pools image features on a fixed $4\times4$ grid to form interaction tokens. Both variants retain the scene-depth conditions derived from $D_0$ and use the same training supervision as the full model.

\begin{table}[H]
\centering\scriptsize\setlength{\tabcolsep}{2pt}
\caption{Regional effects of human inputs, interaction and supervision. Section~\ref{sec:supp-human-inputs} defines the two input ablations. Full and Scene average six sources; Human averages four sources, excluding unreliable EgoHumans and MegaScenes human-region targets. The joint ablation removes both $\mathcal L_{\mathrm{human}}$ and $\mathcal L_{\mathrm{HCAC}}$. AR denotes AbsRel; $\delta_1$ is in percent.}
\label{tab:supp-regional-ablation}
\resizebox{\columnwidth}{!}{\begin{tabular}{lrrrrrr}\toprule
 & \multicolumn{2}{c}{Full} & \multicolumn{2}{c}{Human} & \multicolumn{2}{c}{Scene}\\
\cmidrule(lr){2-3}\cmidrule(lr){4-5}\cmidrule(lr){6-7}
Variant & AR$\downarrow$ & $\delta_1\uparrow$ & AR$\downarrow$ & $\delta_1\uparrow$ & AR$\downarrow$ & $\delta_1\uparrow$\\\midrule
MoGe-3 & 0.1863 & 76.13 & 0.1533 & 85.78 & 0.1855 & 76.12\\
MoGe-3+GS & 0.1622 & 78.40 & 0.0882 & 94.81 & 0.1637 & 77.97\\
w.o. human depth values & 0.1421 & 84.37 & 0.1036 & 94.28 & 0.1412 & 84.38\\
H-MoGe & 0.1308 & 84.91 & 0.0767 & 95.76 & 0.1307 & 84.88\\
w.o. human inputs & 0.1462 & 82.10 & 0.1132 & 92.12 & 0.1449 & 82.20\\
w.o. HCAC loss & 0.1280 & 85.14 & 0.0757 & 95.78 & 0.1277 & 85.12\\
w.o. human scale loss & 0.1353 & 85.04 & 0.0918 & 94.85 & 0.1349 & 85.02\\
w.o. both losses & 0.1289 & 84.99 & 0.0840 & 95.46 & 0.1283 & 84.96\\
w.o. HSI & 0.1468 & 81.50 & 0.0872 & 95.70 & 0.1467 & 81.38\\
\bottomrule\end{tabular}}\end{table}

Compared with \emph{w.o. human depth values} (Table~\ref{tab:ablation} of the main paper), the full model lowers six-source Full AbsRel from 0.1421 to 0.1308 and Scene AbsRel outside human masks from 0.1412 to 0.1307 (Table~\ref{tab:supp-regional-ablation}).

\subsection{Roles of Scene Supervision and HCAC}
\label{sec:supp-scene-hcac-roles}
\paragraph{Complementary spatial support.}
The full-scene term in Sec.~\ref{sec:lossdetails} fits an affine depth relation in each valid multiscale cell, using all valid pixels, including people. HCAC fits a shared relation to each person and the surrounding context, giving each half the fitting weight.

\begin{figure*}[t]
\centering
\includegraphics[width=0.90\textwidth]{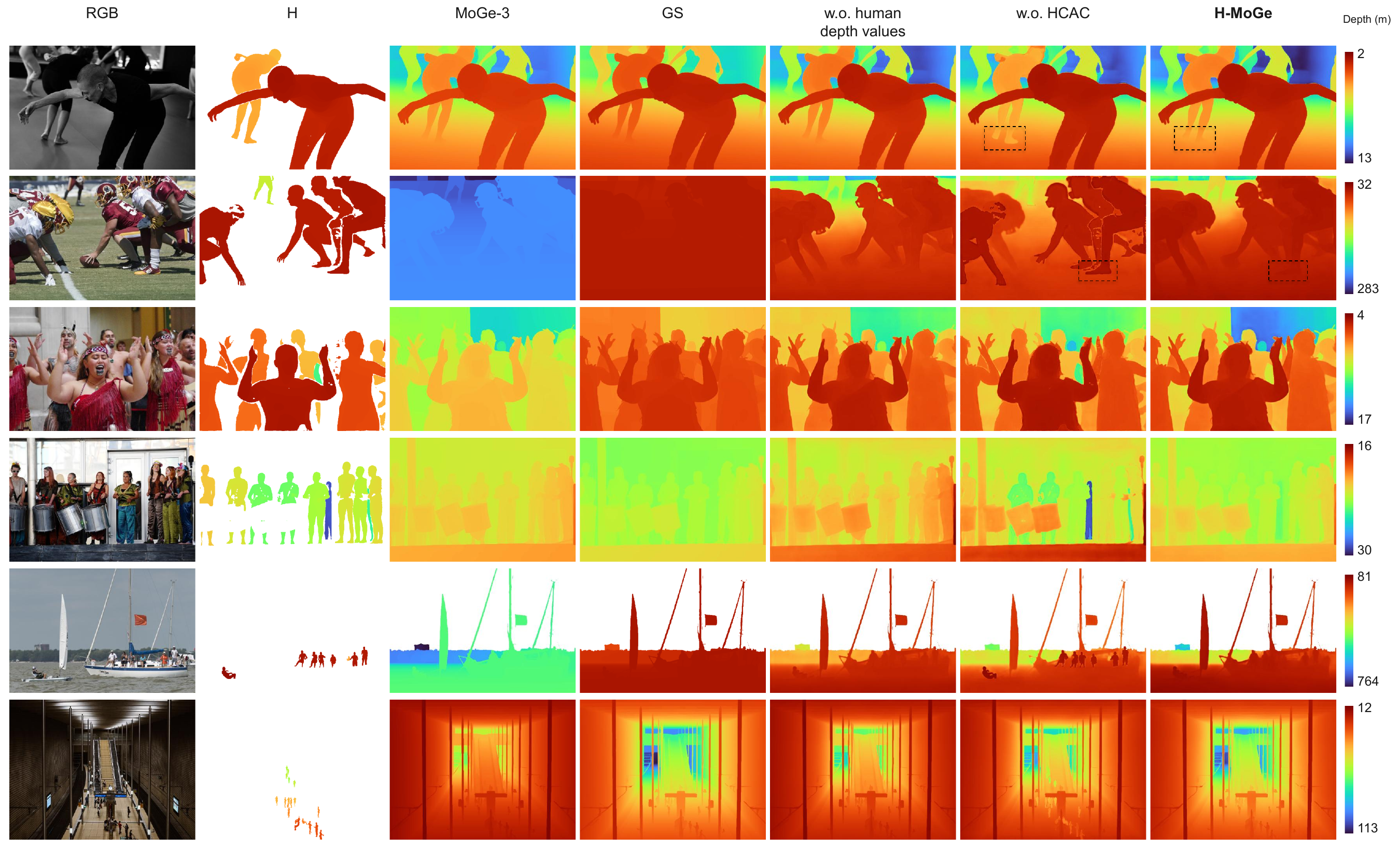}
\caption{Additional qualitative comparisons on OASIS. Each row shares a depth color scale; $H$ denotes recovered human cues. Black dashed boxes mark corresponding foot--ground regions in the variant without HCAC and H-MoGe.}
\label{fig:supp-hcac-detail}
\end{figure*}

\paragraph{Effect on scene relationships.}
With full-scene and human-scale supervision held fixed, adding HCAC lowers OASIS WKDR from 23.72\% to 22.39\% and raises relative-placement accuracy (PCDR) on RH from 67.08\% to 74.58\% (main paper, Tables~\ref{tab:ablation} and~\ref{tab:placement}). These gains in depth ordering and placement come with a rise in six-source Full AbsRel from 0.1280 to 0.1308 and in the OASIS human-scale anomaly rate from 0.08\% to 2.27\%. The two marked foot--ground regions in Fig.~\ref{fig:supp-hcac-detail} show smoother predicted depth transitions between the feet and adjacent ground with HCAC.

\paragraph{Slope bound in the affine fit.}
The default bound $a\geq1$ prevents the fitted reference $aR+b$ from shrinking reference depth differences. Relaxing the bound to $a\geq0$ in both HCAC and the full-scene radial loss, while retaining the positivity constraint $aR+b\geq\epsilon$, lowers six-source Full AbsRel from 0.1308 to 0.1304 and raises OASIS WKDR from 22.39\% to 22.59\%.

\paragraph{Qualitative human--context coherence.}
Figure~\ref{fig:supp-hcac-detail} compares global scaling, the input and loss ablations, and H-MoGe on six OASIS photographs.

\paragraph{Number of human cues.}
Figure~\ref{fig:supp-people-depth-gain} groups the six-source test images by the number of retained human depth cues. H-MoGe improves on MoGe-3+GS in every group on both metrics. The $\delta_1$ gain increases from 0.030 with two cues to 0.192 with ten or more; AbsRel reductions are also generally larger in groups with more cues, though not monotonically. In this pooled multi-source analysis, more cues are associated with larger gains over global scale calibration, consistent with exploiting multiple local scale constraints. Source composition differs across groups, so this trend does not isolate the effect of cue count alone.

\begingroup
\setlength{\intextsep}{4pt}
\begin{figure}[H]
\centering
\includegraphics[width=\columnwidth]{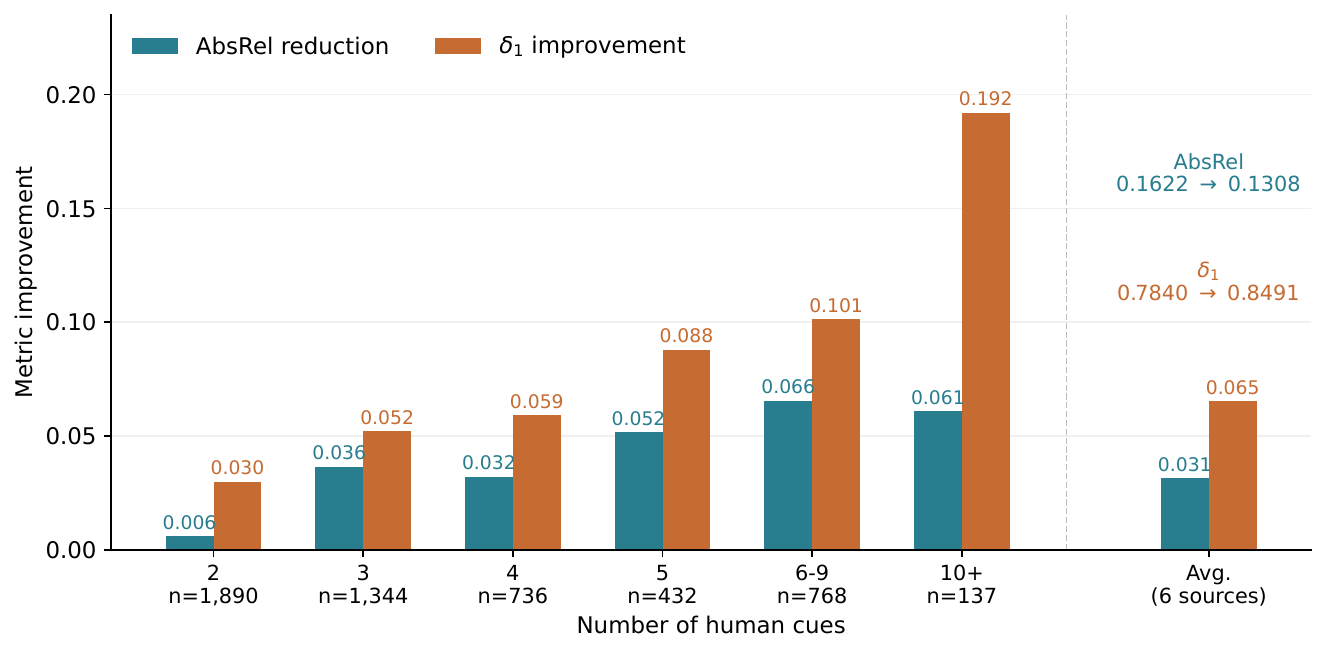}
\caption{Full-depth gains over MoGe-3+GS by human-cue count. Bars show $\mathrm{AbsRel}_{\mathrm{GS}}-\mathrm{AbsRel}_{\mathrm{ours}}$ and $\delta_{1,\mathrm{ours}}-\delta_{1,\mathrm{GS}}$, with $\delta_1$ on its native 0--1 scale. Groups average images equally; Avg averages the six source means equally.}
\label{fig:supp-people-depth-gain}
\end{figure}
\endgroup

\subsection{Interaction Depth}\label{sec:supp-interaction}
Table~\ref{tab:supp-block-depth} varies complete HSI blocks under the same 15k-update schedule. One block already lets every scene token access all human cues and captures most of the AbsRel improvement over w.o. HSI. Additional blocks increase transformation capacity and lower WKDR relative to one block. In the full model, we use four blocks, with the lowest aggregate AbsRel. Two blocks provide comparable accuracy at lower cost. Section~\ref{sec:supp-architecture-cost} compares both with alternative architectures.

\begin{table}[H]
\caption{Interaction depth, accuracy and cost at $720\times1280$, with a $45\times80$ grid and five people plus the null token. Params and GMACs exclude the frozen frontend.}
\label{tab:supp-block-depth}\label{tab:supp-depth-cost}
\centering\scriptsize
\setlength{\tabcolsep}{2pt}
\resizebox{\columnwidth}{!}{
\begin{tabular}{lrrrrrr}\toprule
Variant & Full AR$\downarrow$ & $\delta_1\uparrow$ & WKDR$\downarrow$ & $>3\sigma\downarrow$ & Params & GMACs\\\midrule
w.o. HSI & 0.1468 & 81.50 & 24.71 & 1.58 & -- & --\\\midrule
1 block & 0.1316 & 85.07 & 22.93 & 2.34 & 9.85 & 93.33\\
2 blocks & 0.1310 & 84.90 & 22.34 & 2.18 & 11.95 & 99.02\\
3 blocks & 0.1313 & 84.73 & 22.52 & 2.11 & 14.06 & 104.70\\
4 (H-MoGe) & 0.1308 & 84.91 & 22.39 & 2.27 & 16.16 & 110.39\\
\bottomrule\end{tabular}}
\end{table}

\par\Needspace{7\baselineskip}
\subsection{Training Data and Camera Augmentation}\label{sec:supp-data-augmentation}

Table~\ref{tab:supp-no-oasis} adds OASIS and then zoom-in under the same architecture, losses and 15k-update schedule. Removing OASIS omits its four slots per 24-slot batch without replacement; other sources and loss normalization stay fixed.

\begin{table}[H]
\caption{Adding OASIS training and zoom-in augmentation. $\delta_1$, WKDR and the human-scale anomaly rate ($>3\sigma$) are percentages.}
\label{tab:supp-no-oasis}
\centering\small
\setlength{\tabcolsep}{3pt}
\begin{tabular}{@{}lrrrr@{}}\toprule
& \multicolumn{2}{c}{Six-source mean} & \multicolumn{2}{c}{OASIS}\\
\cmidrule(lr){2-3}\cmidrule(l){4-5}
Training & Full AR$\downarrow$ & $\delta_1\uparrow$ & WKDR$\downarrow$ & $>3\sigma\downarrow$\\\midrule
Neither & 0.1284 & 85.17 & 23.81 & 4.37\\
+ OASIS & 0.1315 & 84.87 & 22.72 & 2.22\\
+ Zoom-in (full) & 0.1308 & 84.91 & 22.39 & 2.27\\
\bottomrule\end{tabular}
\end{table}

Adding OASIS training lowers WKDR from 23.81\% to 22.72\% and the human-scale anomaly rate from 4.37\% to 2.22\%. Adding zoom-in then reduces six-source Full AbsRel from 0.1315 to 0.1308 and further lowers WKDR to 22.39\%.

\section{Additional Method Comparisons}\label{sec:supp-controlled}
\subsection{Comparison with MetricHMSR-Inspired Refinement}
\begin{table*}[t]
\caption{Controlled UNet--ViT refinement after 15k updates. All variants share the ten-source training protocol, 5,307-image metric-depth test set and 1,551-image OASIS cohort. Depth accuracy averages six sources equally. Anomaly rates use the same evaluation cohort. }
\label{tab:supp-pending}
\centering\small
\begin{tabular}{llrrrrr}\toprule
Output / model & Supervision & Full AR$\downarrow$ & $\delta_1$(\%)$\uparrow$ & WKDR(\%)$\downarrow$ & $>3\sigma$(\%)$\downarrow$ & $>5\sigma$(\%)$\downarrow$\\\midrule
Bounded affine & Reference & 0.1554 & 80.93 & 27.04 & 2.50 & 1.34\\
Exp/sinh affine & Reference & 0.1507 & 81.87 & 27.92 & 2.44 & 1.04\\
Exp/sinh affine & Ours & 0.1441 & 83.46 & 22.67 & 6.43 & 2.29\\
Log residual & Ours & 0.1474 & 83.14 & 22.74 & 5.69 & 2.11\\\midrule
H-MoGe & Ours & 0.1308 & 84.91 & 22.39 & 2.27 & 0.90\\
\bottomrule\end{tabular}
\end{table*}

\paragraph{Human-guided scene reconstruction.}
MetricHMSR~\cite{metrichmsr} studies human-guided affine refinement on indoor PROX. We extend its UNet--Transformer design and supervision to our multi-person, multi-source setting, using the same initial MoGe-3 depth, human cues and training mixture. Table~\ref{tab:supp-pending} reports metric depth accuracy, ordinal agreement and scale consistency with the recovered meshes.

\paragraph{Common UNet--ViT backbone.}
The reference takes RGB, initial depth, human depth and its support mask. Initial and human depths share a normalization scale to preserve their ratio. Five convolutional encoder levels have widths 32, 64, 128, 256 and 512. Four 512-dimensional spatial self-attention blocks use eight heads and feed-forward width 1024 at the same scene-grid resolution as our dense-fusion control. The Transformer output is fused with the deepest encoder feature, then decoded through encoder skip connections with widths 256, 128, 64 and 32. The working image and output grids follow the common input protocol, rather than a separate fixed low-resolution canvas. These dimensions and the output adaptations below define our reference implementation based on the published architecture; all hidden features in its encoder and skip paths are learned from its inputs.

\paragraph{Output and supervision variants.}
The relaxed affine variant predicts two fields $a,c$ and forms
\begin{equation}
 s=\exp(a),\qquad b=m_D\sinh(c),\qquad P=sD_0+b,
\end{equation}
where $m_D$ is the median absolute initial depth on valid image content. This adaptation permits signed shifts and removes a fixed correction-amplitude bound. Its objective combines valid-depth reconstruction, human-anchor consistency, and separate total-variation and spatial-variance penalties on the transformed fields $s$ and $b$, with fixed local weights $1$, $0.5$, $0.01$ and $0.01$. Depth reconstruction uses SmoothL1 with $\beta=0.1$, and anchor consistency uses an $L_1$ residual. The bounded variant instead uses $s=1+0.5\tanh(a)$ and $b=0.5m_D\tanh(c)$ with the same objective. These bounds and weights specify our local reference implementation. The log-residual variant predicts one field $\Delta$, uses $P=D_0\exp(\Delta)$, and applies our supervision from Sec.~\ref{sec:lossdetails}. All output heads are zero-initialized to preserve the input depth initially. The backbone and training protocol are shared across these variants. In the exp/sinh-affine variants, nonpositive depth outputs are replaced by $10^{-6}$\,m. An additional exp/sinh-affine model uses our losses while keeping the output head fixed.

\begin{figure*}[t]
\paragraph{Qualitative comparison of supervision.}
In the stadium and running examples in Fig.~\ref{fig:supp-oasis-residual}, the reference-loss variants show sharp transitions in predicted depth along the human silhouettes.

\par\medskip
\begingroup
\centering
\includegraphics[width=\textwidth]{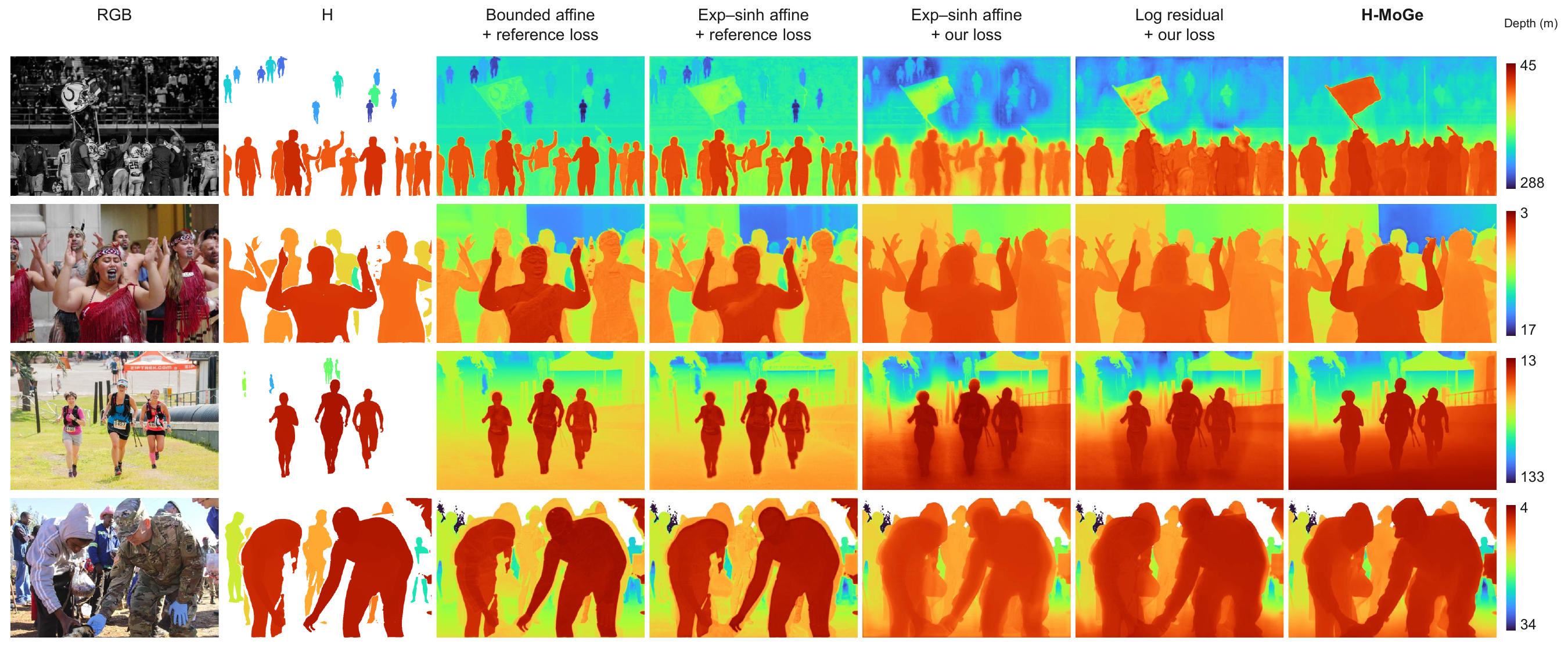}
\caption{Depth predictions with different output parameterizations and supervision on OASIS. $H$ denotes recovered human cues. Methods share a depth color scale for each image, in meters.}
\label{fig:supp-oasis-residual}
\endgroup
\end{figure*}

\paragraph{Supervision with a fixed output head.}
With the UNet--ViT backbone and exp/sinh-affine head fixed, switching from the reference losses to ours lowers Full AbsRel from 0.1507 to 0.1441 and WKDR from 27.92\% to 22.67\% (Table~\ref{tab:supp-pending}). The $>3\sigma$ anomaly rate relative to the recovered meshes rises from 2.44\% to 6.43\%. Figure~\ref{fig:supp-oasis-residual} compares the predicted depth maps.

\paragraph{Architecture and interaction efficiency.}\label{sec:supp-architecture-cost}
Under our supervision, the affine UNet--ViT gives slightly better aggregate depth accuracy than its log-residual counterpart, while log residual gives lower anomaly rates. H-MoGe improves on both output variants. To connect reconstruction quality with computational cost, we next compare three designs using the same log-residual output and our supervision: the UNet--ViT reference, dense fusion of frozen foundation features, and H-MoGe's person-token interaction.

\paragraph{Dense spatial fusion.}
We compare compact person-token interaction with an alternative that represents human cues on the scene grid. At each grid location, a six-channel descriptor contains the measured $\log(H/D_0)$ residual, measured support, appearance support, relative initial log-depth and two image coordinates. A $6\!\rightarrow\!256\!\rightarrow\!512$ MLP embeds this descriptor; its output is added to the scene representation and normalized. The same four interaction blocks then perform self-attention over all scene locations, rather than cross-attention to person tokens. The frozen features, dense refinement decoder, supervision and training schedule are shared. 

\begin{table}[ht]
\caption{Architecture and interaction comparison with shared supervision and log-residual output after 15k updates. Full AR uses the six-source test set; WKDR uses OASIS. Parameters are in millions; GMACs count refinement at $720\times1280$, excluding the frozen frontend.}
\label{tab:supp-dense-fusion}
\centering\footnotesize
\setlength{\tabcolsep}{2pt}
\begin{tabular}{lrrrr}\toprule
Architecture & Full AR$\downarrow$ & WKDR$\downarrow$ & Params & GMACs\\\midrule
UNet--ViT & 0.1474 & 22.74 & 19.93 & 316.12\\
Dense fusion & 0.1302 & 22.43 & 16.16 & 171.40\\
H-MoGe (2 blocks) & 0.1310 & 22.34 & 11.95 & 99.02\\
H-MoGe (4 blocks) & 0.1308 & 22.39 & 16.16 & 110.39\\
\bottomrule\end{tabular}
\end{table}
Table~\ref{tab:supp-dense-fusion} shows the two steps of this comparison. Replacing the learned UNet encoder--decoder with foundation-feature reuse reduces AbsRel from 0.1474 to 0.1302, with the spatial-attention grid, width and depth matched. This tests the overall feature-reuse architecture, including its encoder and decoder. Replacing dense fusion with person-token interaction then preserves similar depth and ordinal accuracy while reducing interaction cost. The two-block H-MoGe variant further reduces parameters and computation, with comparable depth accuracy and slightly lower WKDR.

\paragraph{Interaction computation.}
Let $N$ denote scene-grid locations, $K$ the person-memory length including the null token, $d$ the feature width and $m$ the feed-forward hidden width. Counting projection and matrix-multiplication operations, one complete block requires
\begin{align}
 C_{\mathrm{cross}} &= 2(N+K)d^2+2NKd+2Ndm,\\
 C_{\mathrm{self}} &= 4Nd^2+2N^2d+2Ndm.
\end{align}
For a $45\!\times\!80$ grid and five people, $K=6$ including the null token, $d=512$ and $m=1024$. Four person-token interaction blocks require 22.75 GMACs compared with 83.28 for four dense self-attention blocks, a 72.7\% reduction. These counts cover projections and matrix multiplications within the blocks.

Including the shared refinement decoder, the four-block H-MoGe refiner requires 110.39 GMACs compared with 171.40 for dense fusion, a 35.6\% reduction at the same input size (Table~\ref{tab:supp-dense-fusion}). Both refiners have 16.16M trainable parameters. These counts exclude the frozen frontend.

\subsection{Human Prompts for Depth Completion}
\label{sec:completion-diagnostics}
\begin{table*}[!t]
\caption{Depth completion with human prompts. Each cell is AbsRel / $\delta_1$ (\%). Means give equal weight to sources: four for Human, six for Full and Scene. EgoHumans and MegaScenes human-region targets are excluded from evaluation. LS denotes the released prompt-based least-squares post-alignment; both Any2Full rows share the same network forward.}
\label{tab:completion-regional}
\centering\scriptsize
\setlength{\tabcolsep}{3pt}
\begin{tabular}{llrrrrrrr}\toprule
Method & Region & BEDLAM & BEDLAM2 & EgoBody & EgoHumans & SLOPER & MegaScenes & Mean\\\midrule
PriorDA & Full & 0.5562 / 35.36 & 0.4411 / 34.68 & 0.3857 / 49.77 & 0.3678 / 29.12 & 0.6062 / 35.33 & 0.3686 / 33.25 & 0.4543 / 36.25\\
PriorDA & Human & 0.0581 / 97.57 & 0.1171 / 90.17 & 0.0538 / 96.56 & n/a & 0.1410 / 85.22 & n/a & 0.0925 / 92.38\\
PriorDA & Scene & 0.5934 / 30.37 & 0.4691 / 29.04 & 0.4150 / 44.21 & 0.3610 / 29.77 & 0.6299 / 32.62 & 0.3686 / 33.25 & 0.4728 / 33.21\\
\midrule
OMNI-DC & Full & 0.4725 / 35.70 & 0.4127 / 37.57 & 0.2571 / 54.29 & 0.3835 / 24.75 & 0.2943 / 47.46 & 0.3204 / 42.51 & 0.3568 / 40.38\\
OMNI-DC & Human & 0.0402 / 99.36 & 0.0960 / 95.88 & 0.0434 / 96.94 & n/a & 0.0988 / 88.89 & n/a & 0.0696 / 95.27\\
OMNI-DC & Scene & 0.5067 / 30.51 & 0.4424 / 31.44 & 0.2818 / 48.76 & 0.3779 / 25.05 & 0.3061 / 44.97 & 0.3204 / 42.51 & 0.3726 / 37.21\\
\midrule
Any2Full & Full & 0.4141 / 42.71 & 0.3753 / 41.93 & 0.2768 / 60.11 & 0.3455 / 33.22 & 0.4570 / 40.37 & 0.3261 / 38.18 & 0.3658 / 42.75\\
Any2Full & Human & 0.0438 / 98.92 & 0.0983 / 95.86 & 0.0413 / 97.19 & n/a & 0.1400 / 87.51 & n/a & 0.0808 / 94.87\\
Any2Full & Scene & 0.4429 / 38.16 & 0.4005 / 36.27 & 0.2993 / 55.46 & 0.3396 / 34.03 & 0.4908 / 37.69 & 0.3261 / 38.18 & 0.3832 / 39.97\\
\midrule
Any2Full w/o LS & Full & 0.5733 / 26.23 & 0.5063 / 20.23 & 0.4162 / 44.24 & 0.4782 / 14.46 & 0.4699 / 25.41 & 0.4862 / 14.28 & 0.4883 / 24.14\\
Any2Full w/o LS & Human & 0.1360 / 76.05 & 0.2094 / 55.76 & 0.0962 / 93.57 & n/a & 0.1716 / 77.48 & n/a & 0.1533 / 75.72\\
Any2Full w/o LS & Scene & 0.6065 / 22.28 & 0.5336 / 16.89 & 0.4446 / 38.35 & 0.4760 / 14.71 & 0.4871 / 22.62 & 0.4862 / 14.27 & 0.5056 / 21.52\\
\bottomrule\end{tabular}
\end{table*}

\paragraph{Human prompts.}
Human depth samples are concentrated on body surfaces and may share instance-level scale bias. PriorDA uses local prompt alignment~\cite{priorda}, OMNI-DC integrates depth and gradients~\cite{omnidc}, and Any2Full encodes sparse prompts~\cite{any2full}. We evaluate how these mechanisms propagate predicted human depth beyond its support.

\paragraph{Human versus scene error.}
Table~\ref{tab:completion-regional} reports the complete regional evaluation, including SLOPER4D. PriorDA, OMNI-DC and Any2Full attain mean Human AbsRel of 0.0925, 0.0696 and 0.0808, but their Scene AbsRel values are 0.4728, 0.3726 and 0.3832. H-MoGe gives 0.0767 and 0.1307 on the same Human and Scene source sets. Thus the completion models can be competitive on human regions while leaving substantially larger errors elsewhere. These inputs are predicted human surfaces rather than sensor measurements, so this comparison concerns their use as human-prompted refiners, not their performance under their original sensing conditions.

The two Any2Full rows isolate its released post-alignment while sharing the same forward prediction. Least-squares alignment lowers Full AbsRel from 0.4883 to 0.3658 and Scene AbsRel from 0.5056 to 0.3832. We use the aligned variant in the main comparison; this benefit does not eliminate the gap outside human regions.

\paragraph{Completion configurations.}
All methods receive RGB and the same visible human optical-depth prompts, with unsupported pixels set to zero. We retain released preprocessing and metric-unit restoration. Any2Full uses stage-1 ViT-L at a 518-pixel lower-bound resolution; its paired rows share one prediction and differ only in released least-squares post-alignment. PriorDA uses v1.1 conditioned ViT-B with a DAv2 ViT-B base, height 518 and official local/global alignment. OMNI-DC uses OGNIDC with source $K$, padding to multiples of 16, three resolutions and one GRU iteration. Predictions are restored to native scoring coordinates.

\section{Downstream Human Placement}\label{sec:native-placement}
All depth-guided placement methods start from the same SAM3DB+ANNY meshes and retain their articulation and body shape. BEV uses author-released RH predictions, MA-HMR uses the official checkpoint, and Human3R processes each image independently.

\paragraph{Metrics.}
RH PCDR follows the official evaluator, dividing correct pairs by the number of matched pairs with known depth plus 0.3 times the number of missed people. DOA measures ordering accuracy over matched non-tied pairs with a 0.2\,m tolerance. MuPoTS W-MPJPE measures absolute joint error in the calibrated camera frame without pelvis subtraction or alignment to GT. Root-depth MAE measures the absolute pelvis-depth error over matched people.

\paragraph{Depth-guided optimization.}
The ANNY-fit and DTO baselines adapt their depth constraints to the shared initial meshes. ANNY-fit optimizes per-person root depths and a shared affine mapping to median scene depth, regularized by the body-size priors. DTO fits a shared affine mapping from observed scene depth to initial root depth, weighted by the same priors, and rejects residuals above three standard deviations. Its scale-only variant uses the median root-to-scene depth ratio. Both retain the initialization when the fit has insufficient support or is invalid.

\paragraph{Scale anomalies.}
RH uses $|\gamma_i-1|/\sigma_i$, the relative linear mesh-scale change normalized by the body-size tolerance. The initial meshes have zero change by definition and are excluded from anomaly ranking. OASIS instead uses the log-scale statistic in Sec.~\ref{sec:human-scale-assessment}.

\paragraph{Camera conversion.}
RH provides no ground-truth focal length, so we render the recovered human meshes using the focal length that MoGe-3 estimates for each image. Its placement and scale-anomaly results therefore include camera-estimation error. On MuPoTS, MA-HMR uses calibrated intrinsics in body decoding. For BEV and Human3R, we preserve the predicted root projection $(u,v)$ while converting to calibrated camera parameters, denoted by primes:
\begin{equation}
 z'=z\frac{f'}{f},\qquad
 x'=\frac{u-c_x'}{f_x'}z',\qquad
 y'=\frac{v-c_y'}{f_y'}z'.
\end{equation}
The resulting translation preserves body pose, shape and scale. Human3R retains its original person associations; BEV is rematched after conversion.

\section{Limitations}
\begin{figure}[H]
\centering
\includegraphics[width=\columnwidth]{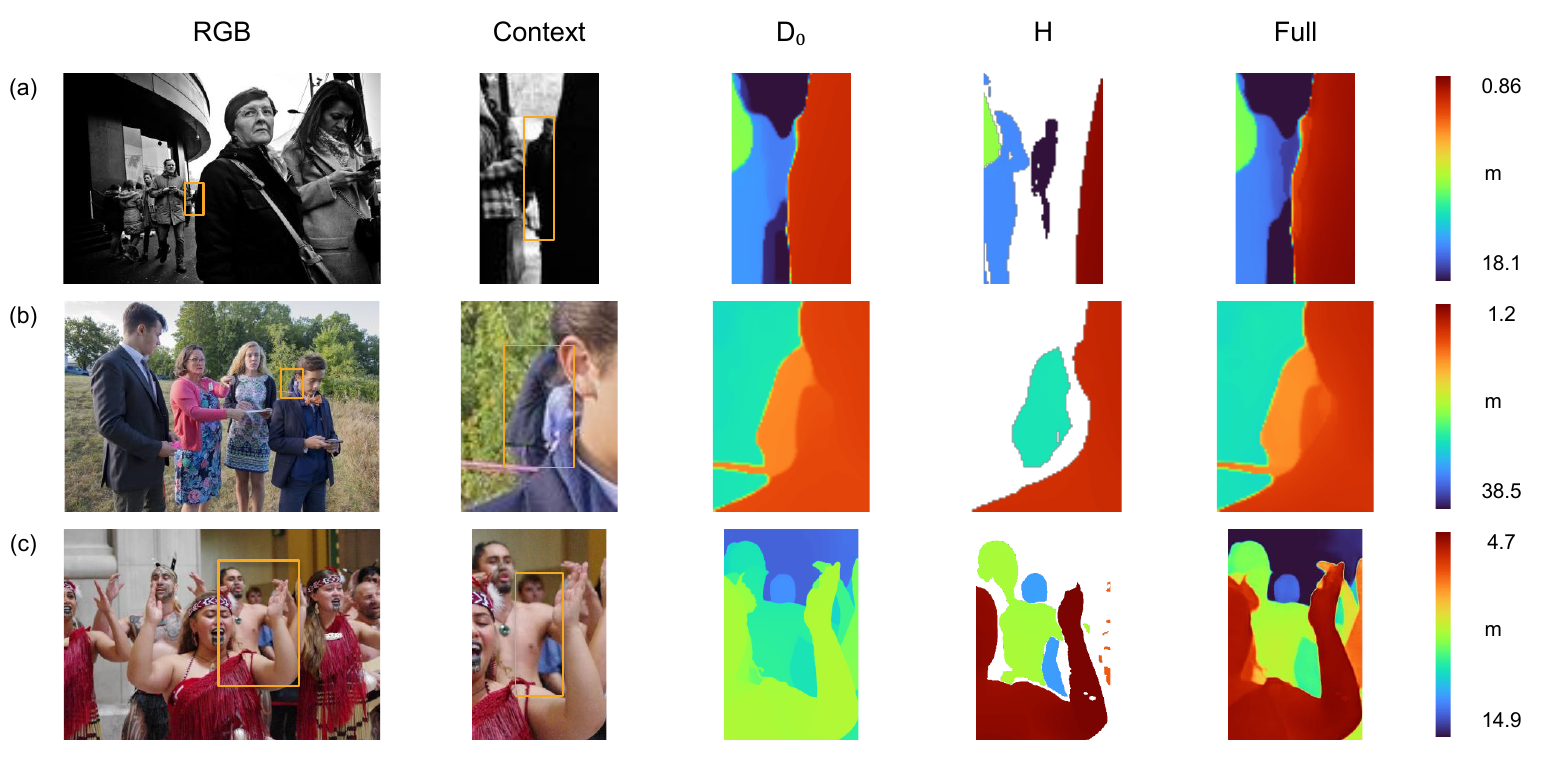}
\caption{Remaining human-scale errors despite recovered human cues $H$. Enlarged views highlight the target person and nearby scene. Depth maps share a logarithmic color scale for each example.}
\label{fig:supp-failures}
\end{figure}

\paragraph{Remaining human-scale errors.}
In Figure~\ref{fig:supp-failures}(a,b), partially occluded people remain near a foreground depth layer despite a farther human cue. Case (c) has substantial visible support yet also retains a scale discrepancy, so small support alone does not explain all failures. Errors in recovered geometry, masks or cameras can also affect the cues; reference-relative anomalies alone cannot identify which estimate is wrong.

\paragraph{Preserving scene shape.}
The image in case (b) improves in ordinal accuracy despite its local scale discrepancy, whereas case (c) worsens. Across OASIS, the $>3\sigma$ scale anomaly rate relative to the recovered meshes falls from 41.54\% for MoGe-3 to 2.27\% for H-MoGe, while WKDR on annotated depth pairs rises from 20.17\% to 22.39\%. Where dense metric supervision is unavailable, the coherence losses use human-calibrated initial depth. This reference provides no independent measurement of errors in the initial scene shape.

\end{document}